\documentclass[11pt]{article}

\usepackage[preprint]{acl}

\usepackage{times}
\usepackage{latexsym}

\usepackage[T1]{fontenc}

\usepackage[utf8]{inputenc}

\usepackage{microtype}

\usepackage{inconsolata}

\usepackage{graphicx}
\usepackage{subcaption}
\usepackage{algorithm}
\usepackage{algpseudocode}
\algnewcommand{\Input}{\item[\textbf{Input:}]}
\usepackage{amsmath}
\usepackage{amssymb}
\usepackage{amsthm}
\newtheorem{proposition}{Proposition}

\usepackage{booktabs}
\usepackage{colortbl}
\definecolor{closehl}{RGB}{226,239,250}
\definecolor{stagnant}{RGB}{250,238,236}
\definecolor{modelblue}{RGB}{230,240,255} 
\definecolor{modelgray}{RGB}{235,235,235}
\definecolor{textblue}{HTML}{4E95D9}
\definecolor{textred}{HTML}{C00000}

\usepackage{booktabs}
\usepackage{multirow}
\usepackage{array}
\usepackage{xcolor}
\usepackage{colortbl}
\usepackage{booktabs}
\usepackage{multirow}
\usepackage[table]{xcolor}
\usepackage{makecell}
\usepackage{adjustbox}

\usepackage{pgfplots}
\pgfplotsset{compat=1.17}
\usepgfplotslibrary{groupplots}
\usetikzlibrary{arrows.meta,positioning,shapes.geometric}
\usepackage{tcolorbox}
\tcbuselibrary{skins,breakable}
\usepackage[commandnameprefix=ifneeded]{changes}
\newcommand{\ours}{\textit{CAFE}}

\title{\textit{CAFE}: Cost-efficient Agentic Explanation of SAE Features\\ via Stagnation-aware Early Stopping}

\author{
Jiaojiao Han$^{1}$\thanks{Equal contribution. Work done during an internship at UC San Diego.} \quad Zhenjie Wan$^{2}$\footnotemark[1] \quad  Xiujin Liu$^{3}$ \quad Jinman Zhao$^{4}$ \\
\textbf{Minghao Guo$^{5}$ \quad Mengru Wang$^{2}$ \quad
Julian McAuley$^{1}$ \quad Xin Xu$^{1}$}\thanks{Corresponding Author.}
\\
$^{1}$UC San Diego, $^{2}$Zhejiang University, $^{3}$University of Michigan, \\$^{4}$University of Toronto, $^{5}$Rutgers University\\
}

\makeatletter
\newcommand{\appendixcatalog}{%
  \section*{Appendix Catalog}%
  \begingroup
    \setcounter{tocdepth}{2}
    \@starttoc{app}
  \endgroup
}
\newcommand{\appsection}[1]{%
  \section{#1}%
  \addcontentsline{app}{section}{\protect\numberline{\thesection}#1}%
}
\newcommand{\appsubsection}[1]{%
  \subsection{#1}%
  \addcontentsline{app}{subsection}{\protect\numberline{\thesubsection}#1}%
}
\makeatother

\begin{document}
\maketitle
\begin{abstract}
Sparse Autoencoders (SAEs) have improved the interpretability of large language models (LLMs) by decomposing dense representations into sparse features, but explaining these features remains a significant challenge. 
Recent agentic explainers tackle this problem by iterative hypothesis refinement and activation-based tests.
However, refinement can continue even when additional tests yield only marginal improvements, resulting in substantial token consumption.
To address this inefficiency, we propose \textbf{\ours} (\textbf{C}ost-efficient \textbf{A}gentic \textbf{F}eature \textbf{E}xplanation), which introduces a stagnation-aware handoff rule to terminate unproductive refinement and uses TokenChange as complementary output-side evidence for terminal verification.
\ours, this automated SAE feature explanation framework, is evaluated on SAEs from different model families with multiple runs.
The extensive experiments show that \ours\ can substantially reduce token consumption for iterative explanation workflows while maintaining competitive explanation quality, compared to the existing iterative agentic baselines.
Further ablations show that stagnation-aware handoff reduces token consumption relative to longer fixed iteration budgets, while additional TokenChange evidence mostly benefits explanation quality. 
Overall, \ours\ achieves a favorable trade-off between explanation quality and token consumption\footnote{Code: \url{https://github.com/jiujiubuhejiu/CAFE}}.

\end{abstract}

\section{Introduction}

Sparse Autoencoders (SAEs) decompose dense model activations into sparse, more monosemantic features, enabling both mechanistic analysis and behavior steering in large language models \citep{bricken2023monosemanticity,cunningham2024sparse,lieberum2024gemmascope,paulo2025automatically,templeton2024scaling}. However, these features remain high-dimensional latent representations whose semantics are not directly accessible. Faithfully translating them into natural-language explanations is therefore critical for their practical use, yet remains a challenging problem, particularly as modern SAEs contain tens of thousands to millions of features \citep{gao2025scaling, ma2025revising}.

Recently, iterative agentic workflows are introduced to propose multiple explanation hypotheses, design test prompts, run activation tests, and refine the hypotheses over many rounds \citep{schwettmann2023find,shaham2024multimodal,han2026sage}. 
Iterative refinement can improve the hypotheses much more than a single-pass method, but it has the cost of ten or more LLM calls per feature \citep{marinllobet2026automated}. 
However, this refinement loop still lacks a principled stopping rule.
Although an additional iteration no longer materially improves a hypothesis, the hypothesis is kept refined, incurring unnecessary cost for limited improvement. 
We call this regime \emph{stagnation}.

To address this weakness, we propose \textbf{C}ost-efficient \textbf{A}gentic \textbf{F}eature \textbf{E}xplanation (\ours), an agentic framework with stagnation-aware early stopping, as shown in Figure~\ref{fig:overview}.
During iterative hypothesis refinement, \ours\ monitors changes in the accumulated support for each hypothesis based on activation tests and applies a stagnation-aware handoff rule when recent changes become small, without making any extra LLM calls. 
Additionally, we incorporate TokenChange \citep{gurarieh2025enhancing} as complementary evidence to improve output-side explanation quality.
Through this stagnation-aware handoff mechanism, CAFE aims to avoid unnecessary refinement while maintaining competitive explanation quality.

We measure \ours's token consumption and the quality of its produced feature explanations on a great number of SAE features from different model families, including Gemma-2-2B \citep{gemma2team2024} and Llama-3.1-8B-Instruct \citep{llama3team2024}.
Our contributions are:
\begin{itemize}
\setlength{\itemsep}{2pt}
\item We identify \emph{stagnation} as a major source of excessive token consumption in iterative SAE feature explanation, where prolonged refinement yields limited improvements in explanation quality.
\item We propose \textbf{\ours}, a cost-efficient agentic framework for SAE feature explanation, with a novel stagnation-aware handoff rule that adaptively terminates unproductive refinement without additional LLM calls.
\item We demonstrate that \ours\ substantially reduces token consumption in iterative SAE feature explanation while maintaining competitive explanation quality.
\end{itemize}

\section{Background}
\label{sec:prelim}

\subsection{SAEs and SAE Feature Explanation}
\label{sec:prelim:sae}
Given the activations $x \in \mathbb{R}^{d}$ of a target LLM, a Sparse Autoencoder (SAE) maps $x$ into a sparse and higher-dimensional latent representation $f \in \mathbb{R}^m$ ($m \gg d$) via an encoder with $W_{\mathrm{enc}} \in \mathbb{R}^{m \times d}$ and $b_{\mathrm{enc}} \in \mathbb{R}^m$, and reconstructs the input as $\hat{x}$ via a decoder with $W_{\mathrm{dec}} \in \mathbb{R}^{d \times m}$ and $b_{\mathrm{dec}} \in \mathbb{R}^d$:
\begin{gather}
    f(x) = \mathrm{ReLU}(W_{\mathrm{enc}}x + b_{\mathrm{enc}}) \\
    \hat{x} = W_{\mathrm{dec}}f(x) + b_{\mathrm{dec}} = \sum_{i=1}^{m} f_i \cdot v_i + b_{\mathrm{dec}}
\end{gather}
where $v_i=W_{\mathrm{dec}}[:, i] \in \mathbb{R}^d$ is the direction of feature $i$. 
The feature activation $f_i \in \mathbb{R}_{\ge 0}$ represents the local intensity of feature $i$.
For each feature $i$, \emph{SAE feature explanation} produces a natural-language description $e_i$ for the concept encoded by $v_i$. 
For each feature \(i\), we collect its top-\(K\) highest activating exemplars $\mathcal{E}_i$ from a corpus \citep{bricken2023monosemanticity}. 
An explainer analyzes $\mathcal{E}_i$ and then generates a feature explanation $e_i$.

\subsection{Iterative Agentic Feature Explanation}
\label{sec:prelim:agentic}
Unlike single-pass explainers \citep{bills2023language, paulo2025automatically} that directly map exemplars to explanations, iterative agentic explainers \citep{han2026sage, marinllobet2026automated, DBLP:journals/corr/abs-2609-35367} frame explanation generation as an iterative refinement process.
\textbf{Since each feature is explained independently, we omit $i$ in the following text to facilitate articulation.}
Take SAGE \citep{han2026sage} as an example.
Given a top-activating exemplar set $\mathcal{E}$ of a feature, an \textbf{Explainer Agent} initially gives a set of candidate explanation hypotheses $\mathcal{H}_0 = \{h_j^{(0)}\}_{j=1}^N$.
Each hypothesis is then independently refined over iterations.
At each iteration $t \in \{1, \dots, T_j\}$, a \textbf{Designer Agent} creates a test prompt $y_j^{(t)}$ to test whether $h_j^{(t)}$ matches the feature.
Then, $y_j^{(t)}$ is fed to the LLM, and an actual feature activation $f_j^{(t)}$ is obtained from the LLM's SAE as the maximum feature activation among all token positions of $y_j^{(t)}$, which we define as an \textit{activation test}.  
The Designer Agent also predicts whether $f_j^{(t)}$ is high or low.
Then, based on the alignment between $f_j^{(t)}$  and the prediction, an \textbf{Analyzer Agent} will decide the next step by labeling $h_j^{(t)}$.
If $h_j^{(t)}$ is labeled `refine', it will be refined into $h_j^{(t+1)}$ and fed into the next iteration.
If $h_j^{(t)}$ is labeled `accept' or `reject' at iteration $T_j \leq T_{\max}$ or when the iteration budget $T_{\max}$ is exhausted, the refinement will stop.
Finally, a \textbf{Reviewer Agent} synthesizes the feature explanation $e$ by summarizing all of the final hypotheses $\{h_j^{T_j}\}_{j=1}^N$.

\subsection{Limitations of Iterative Refinement}
\label{sec:prelim:limitation}

\begin{figure*}[!t]
  \centering
  \includegraphics[width=0.86\textwidth]{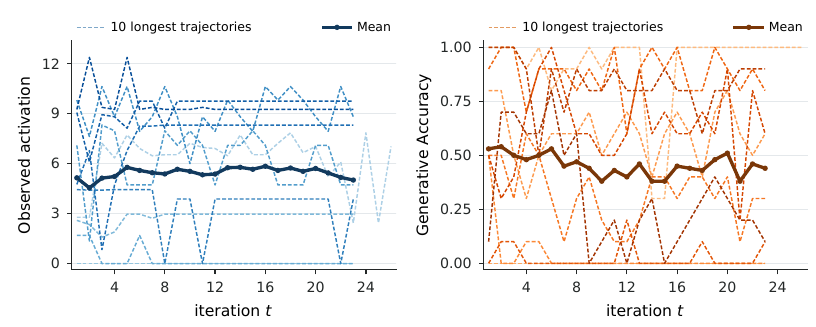}
  \caption{Refinement stagnates: neither the evidence nor the quality
  it buys keeps moving. The ten longest SAGE hypothesis iteration trajectories along their input-centric activation tests. 
  Left: the activation observed from each activation test. 
  Right: the Generative Accuracy of the hypothesis held after that test. Each dashed line is one trajectory, the
  solid line is their mean.}
  \label{fig:teaser}
\end{figure*}

Iterative refinement substantially increases inference cost.
For example, SAGE \citep{han2026sage} uses 7.7 -- 38.2$\times$ the token consumption of the single-pass baselines (Table~\ref{tab:main-results}).
The high consumption of SAGE is mainly caused by a small number of long-running refinement cases.
With GPT-5.4 mini \citep{openai2026gpt54thinking}
as the backbone agent model for SAGE, across 100 Llama-3.1-8B-IT\footnote{\url{https://www.neuronpedia.org/llama3.1-8b-it/resid-post-aa}} features, hypothesis refinement undergoes 4.1 iterations on average, whereas the 95th percentile reaches 23 iterations.
Only 12 of 100 runs contain one hypothesis requiring at least 23 iterations, yet these runs account for 76.0\% of the total non-cached token usage.
To determine whether these long-running refinements provide benefits commensurate with their high cost, we examine the 10 longest Llama hypothesis refinement loops and track the feature activations and the quality of the updated hypothesis measured by Generative Accuracy (\S \ref{sec:exp:settings}) after each activation test, as shown in Figure~\ref{fig:teaser}.
Feature activations saturate early.
Most refinement processes reach their highest feature activation within the first few iterations, while the feature activation remains similar or decreases in the later iterations ((Figure~\ref{fig:teaser}, left).
Hypothesis quality also shows no sustained improvement with continued refinement (Figure~\ref{fig:teaser}, right).
Generative Accuracy varies across refinement processes, but the mean shows no sustained improvement over iterations.
Together, these observations identify a regime we call \textbf{stagnation}: the refinement keeps running even though neither the feature activation evidence nor the resulting hypothesis quality shows sustained improvement, which substantially increases token consumption.

\section{Method}
\label{sec:method}
\begin{figure*}[t]
  \centering
  \includegraphics[width=\textwidth]{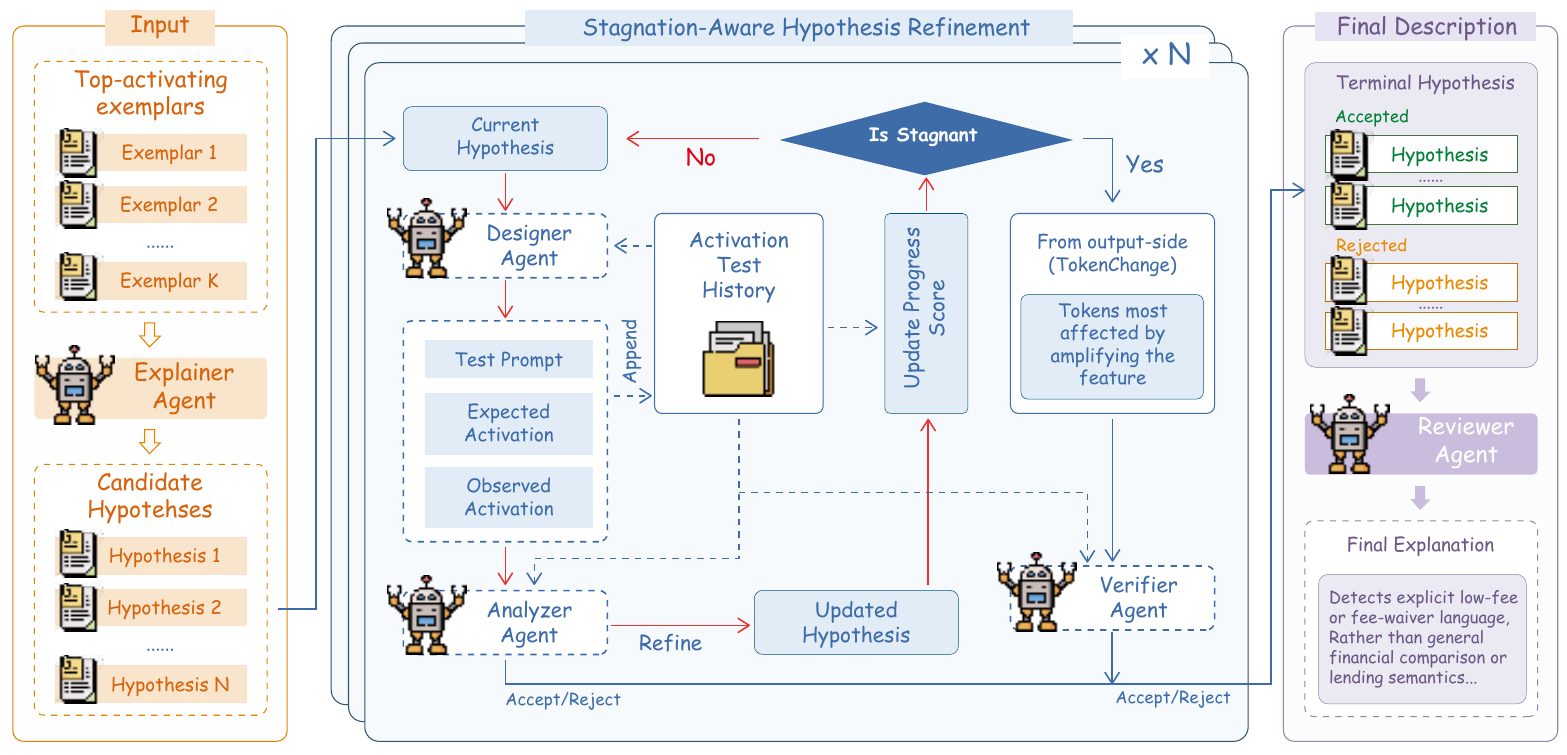}
  \caption{
    \ours\ Overview. 
  }
  \label{fig:overview}
\end{figure*}

Therefore, we propose \textbf{\ours}, a \textbf{cost-efficient} iterative agentic framework to explain SAE features, as shown in Figure \ref{fig:overview}.
\ours\ retains the iterative refinement in
Section~\ref{sec:prelim:agentic} and introduces a \textbf{Stagnation Detection} module to reduce cost through stagnation-aware early stopping.
Furthermore, we apply a post-processing module, \textbf{Terminal Verification} with TokenChange \citep{gurarieh2025enhancing}, as an additional verification evidence to make explanations capture the causal effect of the feature on outputs.
The prompts used in \ours\ for all agents are shown in Appendix \ref{app:close-prompts}.

\subsection{Stagnation Detection}
\label{sec:method:hypothesis_refinement}

\paragraph{Signed Support}
\ours\ first quantifies how strongly a $h_j^{(t)}$ is supported as a feature explanation.
At iteration $t$, instead of only having a prediction that whether $f_j^{(t)}$ is high or low, \ours\  also represents them by $s_j^{(t)}\in\{+1,-1\}$, respectively.
Meanwhile, for each feature, we use $\tau=\frac{1}{2K}\sum_{k=1}^{K} a_k^{\max}$ as a neutral reference of the feature activation, where $a_k^{\max}$ is the maximum feature activation among all token positions of an input text in $\mathcal{E}$ that we recall from Neuronpedia \citep{lin2023neuronpedia}.
For each iteration $t$, we obtain $f_j^{(t)}$ for the present hypothesis $h_j^{(t)}$ from an activation test, and then calculate a \textbf{signed support score} (\textbf{\textit{SS}} $\in [-1, 1]$) to represent the alignment between $h_j^{(t)}$ and the expected feature activation:
\begin{equation}
\text{\textit{SS}}_j^{(t)}=\operatorname{clip}_{[-1,1]}\left(s_j^{(t)}\frac{f_j^{(t)}-\tau}{\tau}\right).
\end{equation}
A positive \textit{SS} indicates $f_j^{(t)}$ lies on the predicted side of the feature-specific activation reference, whereas a negative score indicates that it lies on the opposite side.

\paragraph{Accumulated Support and Progress Score.}
To track how the support for $h_j$ evolves during refinement, we represent the accumulated support after $t$ iterations as a running mean, which is defined as \textbf{Progress Score (\textit{PS})}:
\begin{equation}
    \textit{PS}_j^{(t)}=\frac{1}{t}\sum_{r=1}^{t}SS_j^{(r)}.
\end{equation}
Accordingly, we quantify the change introduced by the latest iteration as
\begin{equation}
   \Delta_j^{(t)} = \left|\textit{PS}_j^{(t)}-\textit{PS}_j^{(t-1)}\right| =
\frac{\left|SS_j^{(t)}-\textit{PS}_j^{(t-1)}\right|}{t}
\end{equation}
where $t \geq 2$.
A large $\Delta_j^{(t)}$ indicates that the latest iteration substantially changes the support for $h_j$, whereas a small one indicates that the Progress Score remains largely unchanged. The numerator measures how different the new support is from the support already accumulated, while $1/t$ is its weight in the updated mean. Hence, repeated iterations make little progress when they no longer materially change the accumulated support, which can be used to quantify stagnation.

\paragraph{Handoff Rule.}
To determine stagnation, we detect marginal progress using the span of the latest $W$ progress scores.
\begin{equation}
R_{j,W}^{(t)}
=
\max_{t-W<r\leq t}\textit{PS}_j^{(r)}
-
\min_{t-W<r\leq t}\textit{PS}_j^{(r)}.
\label{eq:span}
\end{equation}
A small $R_{j,W}^{(t)}$ means that \textit{PS} is changed slightly over recent iterations.
We set a threshold $\varepsilon$ to decide when to early stop the refinement.
At iteration $T_j\geq W$, if $R_{j,W}^{(t)}\leq\varepsilon$, \ours\ stops the refinement
and then a Verifier Agent will apply Terminal Verification to $h_j^{T_j}$, as described in
\S\ref{sec:method:tokenchange_verification}.
A stable Progress Score does not imply that $h_j$ is correct.
It may result from consistently similar support across successive refinements, or from supporting and contradicting outcomes that balance over time. The handoff rule therefore identifies stagnation in over-refinement.
We set $W=3$, the smallest window spanning two consecutive Progress Score
updates, preventing a single small update from triggering handoff.
We select the tolerance $\varepsilon$ once on a held-out set
(\S\ref{sec:exp:settings}).
Since $SS_j^{(t)}, PS_j^{(t)} \in [-1,1]$, the handoff rule also admits a
deterministic worst-case horizon. 
For $W=3$, each hypothesis is
handed to Terminal Verification after at most
$T_\varepsilon = \max\left\{3,\left\lceil \frac{4}{\varepsilon} \right\rceil\right\}$ iterations.
Appendix~\ref{app:proof} provides the detailed formulation.

\subsection{Additional Terminal Verification}
\label{sec:method:tokenchange_verification}
When refinement reaches stagnation, additional input-centric activation tests provide little new evidence, leaving the current hypothesis neither accepted nor rejected.
Moreover, an input-derived hypothesis captures only
what activates the feature, but not how the feature affects model outputs.
Therefore, we implement the terminal verification step using output-centric evidence from TokenChange \citep{gurarieh2025enhancing}, providing complementary evidence for making a terminal decision.
Following \citet{gurarieh2025enhancing}, we run the target model on randomly sampled contexts from Pile \citep{pile} and compare their output logits before and after clamping the target feature activation to $m$ \citep{templeton2024scaling}.
We average the logit changes across contexts and token positions and select the most affected vocabulary tokens as the \emph{TokenChange evidence} (Details in Appendix \ref{app:tokenchange}).
For each hypothesis that reaches stagnation, a \textbf{Verifier Agent} jointly examines its activation-test history and TokenChange evidence to assess whether the input-derived hypothesis is compatible with the feature's output-side behavior, and then labels the hypothesis `accept' or `reject' (Appendix \ref{app:tokenchangeprompt}).
Finally, the Reviewer Agent constructs the final feature explanation based on the labeled hypotheses.

\section{Experiments}

\subsection{Experimental Settings}
\label{sec:exp:settings}

\paragraph{Baselines.}
We evaluate \ours\ by comparing it with two single-pass baselines and one iterative baseline.
The single-pass methods generate a feature description without iterative
hypothesis refinement:
(1) Neuronpedia \citep{lin2023neuronpedia}, which applies the
automated interpretability framework \citep{bills2023language} to synthesize the descriptions of features based on
their max-activating contexts;
(2) EnsembleR \citep{gurarieh2025enhancing}, which combines descriptions derived from complementary evidence, including MaxActivations, the input contexts that most strongly activate the feature, and TokenChange, the output
tokens whose logits are most affected when the feature is amplified.
As for the iterative baselines, we use
(3) SAGE \citep{han2026sage}, which iteratively refines multiple explanation hypotheses using activation tests before synthesizing them into a final feature explanation.
We additionally include
(4) SAGE w/ \ours, which directly adds Stagnation Detection and TokenChange to the SAGE pipeline while retaining its remaining components unchanged, i.e., the original prompts for each agent used in SAGE, which evaluates whether the core \ours\ modules can improve an existing iterative explainer as portable extensions.

\paragraph{LLMs, SAEs, and Features.}
\ours\ is analyzed on features from public residual-stream SAEs of two target LLMs with different sizes and families: gemma-2-2b with \texttt{gemmascope-res-16k}\footnote{\url{https://www.neuronpedia.org/gemma-2-2b/gemmascope-res-16k}} \citep{lieberum2024gemmascope}, and Llama-3.1-8B-Instruct with \texttt{resid-post-aa}\footnote{\url{https://www.neuronpedia.org/llama3.1-8b-it/resid-post-aa}} \citep{marks2024dictionary_learning}. 
Five depth-stratified layers per model are considered, spanning from early semantic processing to high-level abstraction: Layers 3, 8, 14, 20, and 25 for Gemma, and Layers 3, 7, 15, 23, and 27 for Llama. 
For each layer, we randomly sample 20 features, yielding 100 features per target LLM. 
All baselines are evaluated on the same features.
GPT-5.4 and GPT-5.4 mini \cite{openai2026gpt54thinking} are deployed as the agents in all baselines, respectively.

\paragraph{Evaluation Metrics.}
\ours\ is evaluated on two dimensions: token cost with \textbf{Tok}, and explanation faithfulness with \textbf{Generative Accuracy}, \textbf{Input Score} and \textbf{Output Score} following \citet{han2026sage, gurarieh2025enhancing}. 
Tok is the mean non-cached agent tokens consumed per feature in thousands.
Generative Accuracy (GenAcc) and Input Score (Input) measure whether a feature explanation generated by \ours\ aligns with the inputs that actually activate the feature.
Meanwhile, Output Score (Output) assesses whether a feature explanation reflects the feature activation's influence on the model outputs.
Claude Sonnet 5 is used to generate multiple evaluation prompts.
GenAcc, Input, and Output range from 0 to 1, with higher values indicating better explanation.
The details of these metrics are described in Appendix \ref{app:evaluationmetric}.

\begin{table*}[htbp]
\centering
\footnotesize
\setlength{\tabcolsep}{2.4pt}
\renewcommand{\arraystretch}{1.04}

\begin{tabular*}{\textwidth}
{@{\extracolsep{\fill}}llcccccccc@{}}
\toprule
\textbf{Type} & \textbf{Method}
& \multicolumn{4}{c}{\textbf{Gemma-2 2B}}
& \multicolumn{4}{c}{\textbf{Llama-3.1-8B-Instruct}} \\
\cmidrule(lr){3-6}
\cmidrule(lr){7-10}
& &
\makecell{\textcolor{textblue}{Tok (k)}\,$\downarrow$} &
\makecell{\textcolor{textblue}{Output}\\\textcolor{textblue}{(\%)}$\uparrow$} &
\makecell{GenAcc\\(\%)$\uparrow$} &
\makecell{Input\\(\%)$\uparrow$} &
\makecell{\textcolor{textblue}{Tok (k)}\,$\downarrow$} &
\makecell{\textcolor{textblue}{Output}\\\textcolor{textblue}{(\%)}$\uparrow$} &
\makecell{GenAcc\\(\%)$\uparrow$} &
\makecell{Input\\(\%)$\uparrow$}
 \\
\midrule

\rowcolor{modelgray}
\multicolumn{10}{l}{\textit{Agent: GPT-5.4}} \\

& Neuronpedia
& 10.7{\scriptsize\color{black!50}$\pm$1.4}
& 74.6{\scriptsize\color{black!50}$\pm$2.0} & 38.5{\scriptsize\color{black!50}$\pm$0.9} & 84.8{\scriptsize\color{black!50}$\pm$2.0} 
& 32.7{\scriptsize\color{black!50}$\pm$2.8}
& 61.8{\scriptsize\color{black!50}$\pm$3.1} & 29.0{\scriptsize\color{black!50}$\pm$1.4} & 74.2{\scriptsize\color{black!50}$\pm$3.0}  \\

\multirow{-2}{*}{\textbf{Single-pass}}
& EnsembleR
& 26.8{\scriptsize\color{black!50}$\pm$7.6}
& 82.8{\scriptsize\color{black!50}$\pm$2.6} & 56.4{\scriptsize\color{black!50}$\pm$1.3} & 96.0{\scriptsize\color{black!50}$\pm$0.9} 
& 41.5{\scriptsize\color{black!50}$\pm$20.8}
& 66.4{\scriptsize\color{black!50}$\pm$4.0} & 41.3{\scriptsize\color{black!50}$\pm$1.1} & 83.0{\scriptsize\color{black!50}$\pm$2.1}  \\

\midrule

& SAGE
& 349.3{\scriptsize\color{black!50}$\pm$74.1}
& \underline{75.3}{\scriptsize\color{black!50}$\pm$2.5} & \textbf{67.6}{\scriptsize\color{black!50}$\pm$1.3} & \textbf{96.4}{\scriptsize\color{black!50}$\pm$1.0} 
& 319.7{\scriptsize\color{black!50}$\pm$86.2}
& 60.6{\scriptsize\color{black!50}$\pm$2.3} & \underline{62.6}{\scriptsize\color{black!50}$\pm$1.5} & 86.6{\scriptsize\color{black!50}$\pm$1.6}  \\

& SAGE w/ \ours
& \underline{310.7}{\scriptsize\color{black!50}$\pm$85.4}
& 74.6{\scriptsize\color{black!50}$\pm$3.2} & \underline{66.3}{\scriptsize\color{black!50}$\pm$1.3} & 94.9{\scriptsize\color{black!50}$\pm$1.2} 
& \underline{286.0}{\scriptsize\color{black!50}$\pm$70.0}
& \underline{61.3}{\scriptsize\color{black!50}$\pm$3.1} & \textbf{64.5}{\scriptsize\color{black!50}$\pm$2.2} & \underline{87.1}{\scriptsize\color{black!50}$\pm$1.5}  \\

\multirow{-3}{*}{\makecell{\textbf{Iterative}\\\textbf{Agentic}}}
& \textbf{\ours\ (Ours)}
& \textbf{62.9}{\scriptsize\color{black!50}$\pm$0.8}
& \textbf{77.1}{\scriptsize\color{black!50}$\pm$2.4} & \textbf{67.6}{\scriptsize\color{black!50}$\pm$2.0} & \underline{95.2}{\scriptsize\color{black!50}$\pm$1.0} 
& \textbf{72.3}{\scriptsize\color{black!50}$\pm$0.6}
& \textbf{61.8}{\scriptsize\color{black!50}$\pm$1.2} & 58.7{\scriptsize\color{black!50}$\pm$2.7} & \textbf{88.2}{\scriptsize\color{black!50}$\pm$2.1}  \\

\midrule

\rowcolor{modelgray}
\multicolumn{10}{l}{\textit{Agent: GPT-5.4 mini}} \\

& Neuronpedia
& 5.3{\scriptsize\color{black!50}$\pm$2.8}
& 74.5{\scriptsize\color{black!50}$\pm$2.6} & 31.8{\scriptsize\color{black!50}$\pm$2.3} & 84.0{\scriptsize\color{black!50}$\pm$3.5}
& 14.3{\scriptsize\color{black!50}$\pm$10.7}
& 60.8{\scriptsize\color{black!50}$\pm$3.2} & 24.1{\scriptsize\color{black!50}$\pm$1.6} & 67.5{\scriptsize\color{black!50}$\pm$2.3}  \\

\multirow{-2}{*}{\textbf{Single-pass}}
& EnsembleR
& 16.5{\scriptsize\color{black!50}$\pm$8.7}
& 82.4{\scriptsize\color{black!50}$\pm$1.6} & 48.0{\scriptsize\color{black!50}$\pm$1.9} & 90.3{\scriptsize\color{black!50}$\pm$1.4}
& 48.9{\scriptsize\color{black!50}$\pm$14.3}
& 62.2{\scriptsize\color{black!50}$\pm$3.1} & 31.1{\scriptsize\color{black!50}$\pm$1.4} & 78.0{\scriptsize\color{black!50}$\pm$1.7}  \\

\midrule

& SAGE
& 202.4{\scriptsize\color{black!50}$\pm$72.4}
& 73.8{\scriptsize\color{black!50}$\pm$2.1} & 59.0{\scriptsize\color{black!50}$\pm$2.1} & \textbf{93.2}{\scriptsize\color{black!50}$\pm$2.7} 
& 529.0{\scriptsize\color{black!50}$\pm$135.0}
& \underline{59.8}{\scriptsize\color{black!50}$\pm$2.3} & \underline{55.1}{\scriptsize\color{black!50}$\pm$2.5} & \underline{84.8}{\scriptsize\color{black!50}$\pm$1.6}  \\

& SAGE w/ \ours
& \underline{147.4}{\scriptsize\color{black!50}$\pm$30.2}
& \underline{74.1}{\scriptsize\color{black!50}$\pm$2.8} & \underline{59.1}{\scriptsize\color{black!50}$\pm$1.9} & \underline{92.7}{\scriptsize\color{black!50}$\pm$1.7} 
& \underline{195.7}{\scriptsize\color{black!50}$\pm$52.1}
& 59.5{\scriptsize\color{black!50}$\pm$2.4} & \textbf{55.9}{\scriptsize\color{black!50}$\pm$1.5} & \textbf{86.0}{\scriptsize\color{black!50}$\pm$1.5}  \\

\multirow{-3}{*}{\makecell{\textbf{Iterative}\\\textbf{Agentic}}}
& \textbf{\ours\ (Ours)}
& \textbf{50.9}{\scriptsize\color{black!50}$\pm$1.1}
& \textbf{76.5}{\scriptsize\color{black!50}$\pm$2.0} & \textbf{61.7}{\scriptsize\color{black!50}$\pm$1.9} & \textbf{93.2}{\scriptsize\color{black!50}$\pm$1.3} 
& \textbf{59.9}{\scriptsize\color{black!50}$\pm$1.3}
& \textbf{60.1}{\scriptsize\color{black!50}$\pm$3.7} & 46.7{\scriptsize\color{black!50}$\pm$3.4} & 81.5{\scriptsize\color{black!50}$\pm$2.0}  \\

\bottomrule
\end{tabular*}

\caption{
Comparison of agentic explanation baselines.
Results are reported as mean $\pm$ sample standard deviation over eight independent runs.
Bold and underlined values indicate the best and second-best average performance among the iterative agentic baselines, respectively. 95\% confidence intervals are in Table \ref{tab:main-result-repeat8-mean-ci}.
}
\label{tab:main-results}
\end{table*}

\paragraph{Implementation Details.}
For the main comparison, we conduct eight repeated runs for each baseline and \ours\ to account for stochasticity in LLM agent outputs.
Table~\ref{tab:main-results} reports the mean and standard deviation across runs, and Table~\ref{tab:main-result-repeat8-mean-ci} provides the 95\% confidence intervals.
For each feature, we retrieve the top $K=10$ activating exemplars via the Neuronpedia API and initialize four candidate hypotheses following SAGE \citep{han2026sage}.
We use $\varepsilon=0.75$ selected via grid search on held-out features in the following experiments. 
The details of the grid search are in Appendix~\ref{app:hparam-sensitivity}.

\section{Experimental Results and Analysis}
\subsection{Main Results}
\label{sec:exp:main}

\paragraph{\ours\ substantially reduces token consumption.}
As shown in Table \ref{tab:main-results}, \ours\ reduces mean non-cached explanation tokens per feature by \textcolor{textblue}{$\downarrow$74.9–-88.7\%} relative to SAGE across all four model–-agent configurations.
Specifically, \ours\ consumes only 50.9k--72.3k tokens per feature, compared with 202.4k--529.0k for SAGE.  
Notably, \ours\ also shows substantially lower run-to-run variability in token consumption, with standard deviations of only 0.6k--1.3k, lower than those of SAGE and the single-pass baselines Neuronpedia and EnsembleR across all configurations. 
These savings are consistent with the expected effect of stagnation-aware handoff in limiting refinement when activation tests provide little additional support for the hypotheses.
The paired bootstrap 95\% confidence intervals for token differences are entirely below zero across all configurations, as shown in Appendix \ref{app:main-result-repeat8}, further supporting the consistency of these savings.
In addition to non-cached explanation tokens, we also report total agent token consumption and an agent-level API cost breakdown in Appendix~\ref{app:cost-analysis}, where \ours\ reduces total token usage by \textcolor{textblue}{$\downarrow$91.5--98.2\%} relative to SAGE across all four configurations.

\paragraph{CAFE achieves a favorable trade-off between explanation quality and token consumption.}
Compared with SAGE, \ours\ reduces mean non-cached token consumption per feature by \textcolor{textblue}{$\downarrow$74.9\%--88.7\%} while improving mean Output Scores by 0.3--2.7 percentage points across all configurations, as shown in Table \ref{tab:main-results}.
Achieving higher Output Score with substantially fewer tokens supports the rationale for incorporating TokenChange evidence into terminal verification.
Compared with the single-pass baselines, \ours\ consistently achieves substantially higher Generative Accuracy, outperforming the best single-pass baseline by
\textcolor{textblue}{$\uparrow$11.2-17.4} percentage points across all agent models and SAEs.
Among iterative baselines, \ours\ can give the best or the second-best feature explanations in most cases.
These results indicate that \ours\ can still retain the input-side benefits with our stagnation-aware early stopping.
Overall, \ours\ can preserve the quality of SAE feature explanations achieved through iterative refinement while consuming a fraction of SAGE's tokens in most cases, demonstrating a favorable trade-off between token consumption and the quality of the SAE feature explanations produced.

\paragraph{\ours's cost-control mechanism is transferable to SAGE.} 
According to Table \ref{tab:main-results}, integrating Stagnation Detection and TokenChange evidence into SAGE reduces non-cached token consumption by 11.1\%, 10.5\%, 27.2\%, and 63.0\% across the four configurations, respectively. SAGE w/ \ours\ also achieves best or second-best performance on explanation quality in most cases. 
These results demonstrate that \ours's efficiency benefits extend beyond its own explanation pipeline.

\subsection{Ablation Study}
\label{sec:ablation}





\begin{table*}[t]
\centering
\footnotesize
\setlength{\tabcolsep}{1.2pt}
\renewcommand{\arraystretch}{1.12}
\begin{tabular*}{\textwidth}{@{\extracolsep{\fill}}>{\raggedright\arraybackslash}m{4.8cm}*{8}{>{\centering\arraybackslash}m{1.3cm}}@{}}
\toprule
& \multicolumn{4}{c}{\textbf{Llama-3.1-8B-Instruct}} & \multicolumn{4}{c}{\textbf{Gemma-2-2B}} \\
\cmidrule(lr){2-5}\cmidrule(lr){6-9}
\textbf{Setup} & \mbox{\textbf{\textcolor{textblue}{Tok (k)}$\downarrow$}} & \makecell{\textbf{\textcolor{textblue}{Output}}\\\textbf{\textcolor{textblue}{(\%)}$\uparrow$}} & \makecell{\textbf{GenAcc}\\\textbf{(\%)$\uparrow$}} & \makecell{\textbf{Input}\\\textbf{(\%)$\uparrow$}} & \mbox{\textbf{\textcolor{textblue}{Tok (k)}$\downarrow$}} & \makecell{\textbf{\textcolor{textblue}{Output}}\\\textbf{\textcolor{textblue}{(\%)}$\uparrow$}} & \makecell{\textbf{GenAcc}\\\textbf{(\%)$\uparrow$}} & \makecell{\textbf{Input}\\\textbf{(\%)$\uparrow$}} \\
\midrule
\textbf{\ours} & 60.1{\scriptsize\color{black!50}$\pm$1.1} & 63.5{\scriptsize\color{black!50}$\pm$3.5} & 46.5{\scriptsize\color{black!50}$\pm$4.1} & 81.5{\scriptsize\color{black!50}$\pm$3.8} & 48.6{\scriptsize\color{black!50}$\pm$1.1} & 74.0{\scriptsize\color{black!50}$\pm$2.2} & 61.3{\scriptsize\color{black!50}$\pm$2.8} & 97.1{\scriptsize\color{black!50}$\pm$3.5} \\
\ours\ w/o TC & 53.5{\scriptsize\color{black!50}$\pm$3.4} & 63.4{\scriptsize\color{black!50}$\pm$4.8} & 42.2{\scriptsize\color{black!50}$\pm$3.2} & 81.2{\scriptsize\color{black!50}$\pm$3.2} & 46.8{\scriptsize\color{black!50}$\pm$2.4} & 70.8{\scriptsize\color{black!50}$\pm$3.1} & 62.3{\scriptsize\color{black!50}$\pm$4.2} & 96.8{\scriptsize\color{black!50}$\pm$3.6} \\
3-iteration \ours\ w/o SH & 49.6{\scriptsize\color{black!50}$\pm$2.9} & 61.6{\scriptsize\color{black!50}$\pm$3.3} & 45.1{\scriptsize\color{black!50}$\pm$2.2} & 80.7{\scriptsize\color{black!50}$\pm$2.7} & 45.9{\scriptsize\color{black!50}$\pm$1.2} & 74.0{\scriptsize\color{black!50}$\pm$2.5} & 62.5{\scriptsize\color{black!50}$\pm$3.5} & 97.8{\scriptsize\color{black!50}$\pm$2.1} \\
3-iteration \ours\ w/o (SH and TC) & 47.4{\scriptsize\color{black!50}$\pm$1.3} & 60.5{\scriptsize\color{black!50}$\pm$4.7} & 43.3{\scriptsize\color{black!50}$\pm$4.4} & 80.1{\scriptsize\color{black!50}$\pm$4.0} & 45.9{\scriptsize\color{black!50}$\pm$2.2} & 71.0{\scriptsize\color{black!50}$\pm$4.2} & 62.9{\scriptsize\color{black!50}$\pm$3.9} & 97.8{\scriptsize\color{black!50}$\pm$2.1} \\
4-iteration \ours\ w/o SH & 60.4{\scriptsize\color{black!50}$\pm$2.9} & 61.9{\scriptsize\color{black!50}$\pm$4.1} & 45.8{\scriptsize\color{black!50}$\pm$3.0} & 81.0{\scriptsize\color{black!50}$\pm$2.8} & 54.1{\scriptsize\color{black!50}$\pm$0.8} & 76.0{\scriptsize\color{black!50}$\pm$4.0} & 62.1{\scriptsize\color{black!50}$\pm$3.2} & 96.2{\scriptsize\color{black!50}$\pm$2.4} \\
4-iteration \ours\ w/o (SH and TC) & 60.6{\scriptsize\color{black!50}$\pm$3.5} & 63.3{\scriptsize\color{black!50}$\pm$4.3} & 44.7{\scriptsize\color{black!50}$\pm$3.3} & 83.3{\scriptsize\color{black!50}$\pm$2.8} & 56.4{\scriptsize\color{black!50}$\pm$1.4} & 71.4{\scriptsize\color{black!50}$\pm$4.2} & 61.8{\scriptsize\color{black!50}$\pm$3.0} & 93.6{\scriptsize\color{black!50}$\pm$3.1} \\
5-iteration \ours\ w/o SH & 70.2{\scriptsize\color{black!50}$\pm$2.7} & 63.2{\scriptsize\color{black!50}$\pm$6.0} & 45.5{\scriptsize\color{black!50}$\pm$3.3} & 80.7{\scriptsize\color{black!50}$\pm$3.2} & 69.4{\scriptsize\color{black!50}$\pm$3.5} & 73.7{\scriptsize\color{black!50}$\pm$3.0} & 65.3{\scriptsize\color{black!50}$\pm$4.1} & 98.1{\scriptsize\color{black!50}$\pm$2.3} \\
5-iteration \ours\ w/o (SH and TC) & 71.6{\scriptsize\color{black!50}$\pm$4.5} & 62.2{\scriptsize\color{black!50}$\pm$4.9} & 45.4{\scriptsize\color{black!50}$\pm$2.8} & 81.2{\scriptsize\color{black!50}$\pm$3.7} & 66.0{\scriptsize\color{black!50}$\pm$2.0} & 72.6{\scriptsize\color{black!50}$\pm$4.4} & 65.9{\scriptsize\color{black!50}$\pm$2.4} & 97.8{\scriptsize\color{black!50}$\pm$1.6} \\
6-iteration \ours\ w/o SH & 82.0{\scriptsize\color{black!50}$\pm$3.5} & 64.3{\scriptsize\color{black!50}$\pm$5.1} & 48.1{\scriptsize\color{black!50}$\pm$5.0} & 81.0{\scriptsize\color{black!50}$\pm$3.8} & 77.4{\scriptsize\color{black!50}$\pm$4.7} & 73.9{\scriptsize\color{black!50}$\pm$3.5} & 64.4{\scriptsize\color{black!50}$\pm$3.0} & 97.4{\scriptsize\color{black!50}$\pm$2.7} \\
6-iteration \ours\ w/o (SH and TC) & 82.2{\scriptsize\color{black!50}$\pm$5.2} & 61.8{\scriptsize\color{black!50}$\pm$3.3} & 46.6{\scriptsize\color{black!50}$\pm$3.2} & 83.3{\scriptsize\color{black!50}$\pm$4.4} & 75.3{\scriptsize\color{black!50}$\pm$2.3} & 71.2{\scriptsize\color{black!50}$\pm$2.8} & 64.0{\scriptsize\color{black!50}$\pm$4.5} & 96.8{\scriptsize\color{black!50}$\pm$2.3} \\
Early TC Evidence  & 70.2{\scriptsize\color{black!50}$\pm$2.2} & 61.7{\scriptsize\color{black!50}$\pm$4.1} & 42.7{\scriptsize\color{black!50}$\pm$3.3} & 83.0{\scriptsize\color{black!50}$\pm$4.5} & 59.8{\scriptsize\color{black!50}$\pm$1.7} & 76.7{\scriptsize\color{black!50}$\pm$3.3} & 62.4{\scriptsize\color{black!50}$\pm$2.5} & 97.4{\scriptsize\color{black!50}$\pm$1.9} \\
\bottomrule
\end{tabular*}
\caption{TC: TokenChange. SH: Stagnation-aware handoff rule. Ablation results with GPT-5.4 mini on two target models, reported as mean $\pm$ sample standard deviation over eight runs. Tok denotes non-cached explanation tokens per feature in thousands. Adaptive configurations use $(W,\varepsilon)=(3,0.75)$.}
\label{tab:ablation}
\end{table*}

\paragraph{Experimental Setups.} 
We conduct an ablation study on 50 Gemma-2 2B and Llama-3.1-8B Instruct SAE features with eight repeated runs per configuration.
To evaluate the contributions of early stopping with the proposed stagnation-aware handoff rule (SH) and additional TokenChange (TC) evidence, we compare the full \ours\ with ten variants organized into four groups:
(1) \ours\ w/o TC removes TokenChange evidence from terminal verification while retaining activation evidence;
(2) $k$-iteration \ours\ w/o SH, with $k\in\{3,4,5,6\}$, replaces stagnation-aware handoff with a fixed budget of $k$ refinement iterations per unresolved hypothesis while retaining TokenChange evidence in terminal verification;
(3) $k$-iteration \ours\ w/o (SH and TC) uses the same four fixed budgets and additionally removes TokenChange evidence from terminal verification;
(4) Early TC Evidence moves TokenChange evidence from terminal verification into the inputs for Analyzer Agent during refinement, alongside its use in terminal verification.
This design tests whether stagnation-aware handoff offers a better trade-off between token use and explanation quality than simply setting a lower fixed iteration budget. 
It also tests whether TokenChange improves explanation quality and whether providing it for terminal verification is better than during refinement.
Table \ref{tab:ablation} and Table \ref{tab:ablation-gpt54} report the mean and sample standard deviation across eight runs, with implementation details in Appendix~\ref{app:ablation-repeat8}

\paragraph{Early stopping with our proposed stagnation-aware handoff rule substantially reduces token consumption.}
First, we figure out whether \ours's token savings come from early stopping based on stagnation-aware handoff or can be reproduced by simply imposing a low fixed iteration budget.
We compare stagnation-aware handoff with a range of fixed iteration budgets (\ours\ w/o SH), as shown in Table \ref{tab:ablation}. 
On the Llama model, replacing our stagnation-aware handoff with a six-iteration budget increases mean token consumption from 60.1k to 82.0k, corresponding to \textcolor{textblue}{$\downarrow$26.7\%} fewer tokens with \ours.
To examine whether a shorter fixed budget provides a better trade-off, we further compare \ours\ with the four- and five-iteration variants. 
We obtain higher mean Output, GenAcc, and Input scores with \ours\ while using 60.1k tokens, compared with 60.4k and 70.2k, respectively. 
In particular, we save 14.4\% of tokens relative to the five-iteration variant while improving all quality scores.
We observe a similar pattern of token savings on the Gemma model: \ours\ uses \textcolor{textblue}{$\downarrow$37.2\%} fewer tokens than the six-iteration variant and \textcolor{textblue}{$\downarrow$10.2\%} fewer than the four-iteration variant.
Although 2.7k--10.5k fewer tokens per feature than \ours\ across the four configurations with a three-iteration budget, \ours\ achieves higher mean Output and GenAcc scores in three of the four configurations, including both target models with GPT-5.4 (Table \ref{tab:ablation} and \ref{tab:ablation-gpt54}).
These results illustrate the effect of stagnation-aware early stopping on reducing token consumption.

\paragraph{Terminal Verification improves explanation quality by providing complementary TokenChange evidence.}
Then, we examine the effect of the Terminal Verification module on explanation quality by removing TokenChange evidence.
With stagnation-aware handoff, adding TC evidence raises the mean Output Score on Gemma from 70.8\% to 74.0\% with GPT-5.4 mini (Table~\ref{tab:ablation}) and from 74.5\% to 79.9\% with GPT-5.4 (Table~\ref{tab:ablation-gpt54}).
On Llama, the corresponding gains are 0.1 and 2.5 percentage points, respectively. 
Under fixed iteration budgets, adding TC evidence raises the mean Output Score on Gemma by 1.1 to 4.8 percentage points across all four budgets with both agent models. 
On Llama, the mean Output Score improves at three of the four budgets with GPT-5.4 mini and at one of the four with GPT-5.4. 
Furthermore, the results of integrating TC evidence during refinement instead of terminal verification show that the earlier TC evidence largely increases token consumption and lowers explanation quality in most cases, which illustrates that our TC evidence usage during terminal verification is better than its usage during refinement.
Overall, these results support the idea that using TC evidence as output-side evidence in terminal verification can improve explanation quality in most cases.

\section{Related Work}
\label{app:related}

\paragraph{Automated interpretation of model internals.}
A large body of work generates natural-language descriptions of model internals at scale \cite{mechanist, Zhang2026TowardsPK}, beginning with the explainer--simulator paradigm of \citet{bills2023language}, in which one LLM drafts a description of a neuron from its top-activating exemplars and a second LLM scores the description by simulating activations. 
Sparse autoencoders shifted the unit of analysis from polysemantic neurons to sparse features \citep{bricken2023monosemanticity,cunningham2024sparse,templeton2024scaling, DBLP:journals/corr/abs-2608-13538}, and large open SAE suites such as Gemma Scope \citep{lieberum2024gemmascope}, on which we evaluate, made feature description a problem of scale \citep{gao2025scaling,paulo2025automatically}. This scale has motivated cheaper specialized describer models \citep{choi2024scaling}.
A key bottleneck is that exemplar-driven descriptions can be brittle under causal evaluation, as shown by \citet{huang2023rigorously}, creating pressure for methods that gather evidence during interpretation rather than only after synthesis.

\paragraph{Agentic feature interpretation.}
A second line of work treats interpretation as active experimentation by an LLM agent. The Automated Interpretability Agent of \citet{schwettmann2023find} frames description as hypothesis-driven probing of black-box functions, and MAIA \citep{shaham2024multimodal} equips a multimodal agent with exemplar, synthesis, and image-editing tools to explain vision neurons. For SAE features specifically, SAGE \citep{han2026sage} is the closest predecessor: it formulates multiple candidate explanations, designs targeted activation experiments, and iteratively refines explanations from empirical activation feedback. Related systems couple similar refinement loops with agentic feature discovery and report an order-of-magnitude LLM-call overhead over one-shot description, with 13 calls per feature versus one \citep{marinllobet2026automated}. These systems expose the stagnation bottleneck: once interpretation becomes an experiment loop, quality is no longer the only concern, because additional refinement can keep consuming LLM calls, activation queries, and wall-clock time even when the evidence has stopped changing. Existing systems largely control this cost through external stopping mechanisms, including agent discretion \citep{schwettmann2023find,shaham2024multimodal}, fixed iteration budgets \citep{han2026sage}, and hand-tuned convergence heuristics over hypothesis rankings \citep{marinllobet2026automated}. More general autoresearch systems further show that agents can evolve interpretability tools themselves \citep{singh2026agenticimodels}, but do not specify how feature-level evidence dynamics should govern stopping \citep{DBLP:journals/corr/abs-2610-37676}.

\paragraph{Output-centric evidence.}
Activation steering showed that residual-stream interventions can causally influence model outputs \citep{turner2023steering,rimsky2024steering}.
Building on this output-side access, \citet{gurarieh2025enhancing} argue that input-centric descriptions produced from maximally activating context miss what a feature does to model outputs and propose VocabProj and TokenChange descriptions, ensembling them with input-centric ones. At the same time, \citet{riegler2026pairwise} show that generated steering responses can be non-monotonic in the steering coefficient and can interact across features. These results shift the question from whether output-centric evidence is useful in general to when it should enter an agentic interpretation workflow. \ours\ uses the fixed-context, full-vocabulary TokenChange evidence and delays its consumption until the input-side refinement loop has stopped producing additional evidence.

\section{Conclusion}
\label{sec:conclusion}
In this work, we propose \ours, a cost-efficient agentic framework for SAE feature explanation that introduces stagnation-aware early stopping to avoid unnecessary iterative refinement, with complementary TokenChange evidence for terminal verification.
Extensive experiments demonstrate that CAFE substantially reduces token consumption by 74.9–-88.7\% relative to SAGE while maintaining competitive explanation quality. We further show that its efficiency benefits can be transferred to another existing iterative agentic explanation framework, SAGE, demonstrating the portability of CAFE's cost-control mechanism.
Ablation studies further demonstrate the efficiency benefits of stagnation-aware handoff over fixed-iteration stopping strategies.

\section*{Limitations}
Our evaluation is only based on two target LLMs due to the limited existing open-source SAEs.
Although these settings cover different target-model families, model scales, feature depths, and agent capabilities, they do not establish that \ours\ generalizes to larger or multilingual target models, other feature locations, different SAE architectures and dictionary sizes, or broader range of agent backbones. 
Our conclusions also rely on automated evaluation with a single evaluator agent, following \citet{han2026sage, gurarieh2025enhancing}. 
While these metrics capture complementary aspects of input- and output-side faithfulness, they may not fully reflect semantic precision, interpretability, or practical usefulness and may inherit evaluator-specific biases.

\section*{Ethical Considerations}
All code is publicly released.
Except for LLMs used in the experiments, only ChatGPT is used to polish writing.

\section*{Acknowledgment}
We thank Mingyu Jin for helpful feedback and suggestions on this work.


\bibliography{custom}


\appendix
\label{sec:appendix}

\appendixcatalog

\appsection{Method Details}
\label{app:method}

\appsubsection{Deterministic Handoff Bound}
\label{app:proof}

We prove a deterministic handoff bound for a general window size $W$.
Recall that the Progress Score after $t$ activation tests is
\[
PS_j^{(t)}
=
\frac{1}{t}\sum_{r=1}^{t}SS_j^{(r)},
\]
where each signed support score satisfies
$SS_j^{(r)}\in[-1,1]$.
At iteration $t\geq W$, the handoff statistic is
\[
R_{j,W}^{(t)}
=
\max_{t-W<r\leq t}PS_j^{(r)}
-
\min_{t-W<r\leq t}PS_j^{(r)}.
\]

\begin{proposition}
\label{prop:handoff-general}
For integers $W\geq2$ and $t\geq W$,
\begin{equation}
R_{j,W}^{(t)}
\leq
\frac{2(W-1)}{t}.
\label{eq:general-handoff-bound}
\end{equation}
This bound is tight. Consequently, for any $\epsilon>0$, the handoff
condition $R_{j,W}^{(t)}\leq\epsilon$ is guaranteed to hold no later
than
\begin{equation}
T_{\epsilon}
=
\max\!\left\{
W,
\left\lceil
\frac{2(W-1)}{\epsilon}
\right\rceil
\right\}.
\label{eq:general-handoff-horizon}
\end{equation}
\end{proposition}

›
\begin{proof}
For readability, we omit the hypothesis index $j$ and write
$\textit{PS}^{(r)}=\textit{PS}^{(r)}_j$ and $\textit{SS}^{(r)}=\textit{SS}^{(r)}_j$.
For any two iterations $1 \leq r < r'$,
the accumulated support at iteration $r'$ consists of the support from the first $r$ iterations and that from the subsequent iterations, indexed by $u=r+1,\ldots,r'$:
\begin{equation}
r'\textit{PS}^{(r')}
=
rPS^{(r)}
+
\sum_{u=r+1}^{r'} \textit{SS}^{(u)}.
\label{eq:app_support_decomposition}
\end{equation}
\begin{equation}
\textit{PS}^{(r')}-\textit{PS}^{(r)}
=
\frac{1}{r'}
\sum_{u=r+1}^{r'}
\left(\textit{SS}^{(u)}-\textit{PS}^{(r)}\right).
\label{eq:app_ps_difference}
\end{equation}
Since each $\textit{SS}^{(u)}$ lies in $[-1,1]$, their mean $\textit{PS}^{(r)}$ also lies in $[-1,1]$. Each difference inside the sum in Equation (\ref{eq:app_ps_difference}) therefore has absolute value at most 2. By the triangle inequality,
\begin{equation}
\begin{aligned}
\left|\textit{PS}^{(r')}-\textit{PS}^{(r)}\right|
&\leq
\frac{1}{r'}
\sum_{u=r+1}^{r'}
\left|\textit{SS}^{(u)}-\textit{PS}^{(r)}\right| \\
&\leq \frac{2(r'-r)}{r'}.
\end{aligned}
\label{eq:app_pairwise_bound}
\end{equation}
The span $R^{(t)}_{j,W}$ is the largest absolute difference between any two Progress Scores in the window
$\textit{PS}^{(t-W+1)},\ldots,\textit{PS}^{(t)}$.
For any two iterations $t-W+1 \leq r < r' \leq t$,
we have $r \geq t-W+1$ and $r' \leq t$. Hence,
\begin{equation}
\begin{aligned}
\frac{r'-r}{r'}
&=1-\frac{r}{r'} \\
&\leq 1-\frac{t-W+1}{t}
=\frac{W-1}{t}.
\end{aligned}
\label{eq:app_window_ratio}
\end{equation}
Combining Equation (\ref{eq:app_pairwise_bound}) and (\ref{eq:app_window_ratio}) gives $R^{(t)}_{j,W}\leq 2(W-1)/t$, proving Equation \ref{eq:general-handoff-bound}.
To show that this span bound is tight at a fixed iteration $t$, consider the support sequence
\begin{equation}
\textit{SS}^{(u)}=
\begin{cases}
+1, & 1 \leq u \leq t-W+1, \\
-1, & t-W+1 < u \leq t.
\end{cases}
\label{eq:app_tightness_sequence}
\end{equation}
The Progress Score at the start of the window is $\textit{PS}^{(t-W+1)}=1$. The subsequent $W-1$ Progress Scores decrease monotonically, ending at $\textit{PS}^{(t)}=1-2(W-1)/t$. The resulting span is therefore $R^{(t)}_{j,W}=2(W-1)/t$, establishing tightness.
Finally, for $\epsilon>0$, Equation (\ref{eq:general-handoff-bound}) ensures that $R^{(t)}_{j,W}\leq\epsilon$ whenever $t \geq \lceil 2(W-1)/\epsilon \rceil$. A complete window is available only when $t \geq W$. Combining these two requirements gives the guaranteed handoff upper bound in Equation (\ref{eq:general-handoff-horizon}).
\end{proof}

\paragraph{The case $W=3$.}
For the window size used in CAFE, Equation (\ref{eq:general-handoff-bound}) becomes $R^{(t)}_{j,3}\leq 4/t$, and Equation (\ref{eq:general-handoff-horizon}) becomes
\begin{equation}
T_{\epsilon}
=
\max\left\{
3,\left\lceil\frac{4}{\epsilon}\right\rceil
\right\}.
\label{eq:app_handoff_bound_w3}
\end{equation}
For $\epsilon\in\{0.30,0.50,0.75\}$, the handoff condition is therefore guaranteed to hold within 14, 8, and 6 activation tests, respectively, if refinement continues that long.
This guarantee follows from the bounded support scores
and their cumulative mean. It requires no additional assumptions about the test prompts, activation outcomes, or the Designer Agent's behavior. The Analyzer Agent may accept or reject a hypothesis earlier; any hypothesis still undergoing refinement at $T_{\epsilon}$ must satisfy the handoff condition. These values are guaranteed upper bounds on handoff time, rather than exact latest possible first-handoff times.

\appsubsection{Terminal Verification with TokenChange}
\label{app:tokenchange}
Following \citet{gurarieh2025enhancing}, we compute TokenChange evidence to characterize how intervening on a feature affects the model's output logits.
For each feature, we sample 32 contexts of 32 tokens each from the Pile subset\footnote{\url{https://huggingface.co/datasets/NeelNanda/pile-10k}}.
The sampling seed is determined by the feature's identity, making the sampled contexts reproducible.
We run the target model on the same contexts under three conditions: without intervention, with the target feature activation fixed to $m=$+10, and with it fixed to $m=$-10.
Under each intervention, we replace the target feature's activation at every token position with $m$.
For each intervention, we subtract the output logits obtained without intervention from those obtained with intervention. 
We then average these differences across all sampled contexts and token positions, yielding one mean logit difference for each vocabulary token.
A positive difference indicates that the intervention increases the token's logit, whereas a negative difference indicates that it decreases the token's logit.
For each of the two intervention values, we retain the ten tokens with the largest mean logit increases and the ten with the largest mean logit decreases. 
These four groups contain 40 token entries in total. 
We combine the groups into a single list of decoded token strings and remove duplicates while preserving their order.
The resulting list constitutes the TokenChange evidence provided to the Verifier Agent.
TokenChange evidence depends on the feature rather than on a particular explanation hypothesis. 
We therefore compute and cache it once per feature and reuse it across all hypotheses for that feature. 
When a hypothesis reaches the handoff condition, the Verifier Agent receives the current hypothesis, its activation-test history, and this deduplicated token list, as specified in Appendix \ref{app:tokenchangeprompt}.
The evidence describes changes in vocabulary logits.
The listed tokens are not generated continuations and are not guaranteed to appear in the model's output.

\appsection{Prompts Used by CAFE}
\label{app:close-prompts}
\newcommand{\closevar}[1]{\(\langle\text{\itshape #1}\rangle\)}

\newenvironment{closeprompt}{%
  \begin{quote}\small\ttfamily\raggedright
  \setlength{\parindent}{0pt}\setlength{\parskip}{3pt}%
}{%
  \end{quote}
}

\appsubsection{Initial Hypothesis Generation}

\paragraph{System Prompt.}
\begin{closeprompt}
You are the Explainer module in CAFE, an SAE feature interpretation workflow.
Infer distinct, falsifiable semantic hypotheses from real top-activating
exemplars. Each hypothesis must be a positive claim about what the feature
represents or detects. Do not create a "negative-control hypothesis"; controls
belong to the test Designer. Avoid broad topic labels and avoid treating one
token as the whole feature unless the evidence supports it.

Return one JSON object only:

\{"hypotheses": [\{"text": "...", "rationale": "...",
"predicted\_triggers": ["..."], "predicted\_non\_triggers": ["..."]\}]\}
\end{closeprompt}

\paragraph{User Prompt.}
\begin{closeprompt}
\{\newline
\hspace*{1em}"feature": \closevar{feature},\newline
\hspace*{1em}"hypothesis\_bounds": \{"minimum": 4, "maximum": 4\},\newline
\hspace*{1em}"exemplars": \closevar{exemplars}\newline
\}
\end{closeprompt}

\appsubsection{Designer Agent for Activation Test}

\paragraph{System Prompt.}
\begin{closeprompt}
You are the Designer module in CAFE. Design exactly one short input that
distinguishes the current SAE feature hypothesis from a supplied alternative
hypothesis. Use all prior tests to avoid repetition. Choose an explicit
expected direction: "high" if the feature should activate, or "low" for a
negative/control case. Prefer a minimal contrast that tests one boundary.

Return one JSON object only:

\{"prompt": "...", "expected\_direction": "high|low", "rationale": "...",
"target\_distinction": "..."\}
\end{closeprompt}

\paragraph{User Prompt.}
\begin{closeprompt}
\{\newline
\hspace*{1em}"hypothesis": \{\newline
\hspace*{2em}"id": \closevar{h},\newline
\hspace*{2em}"text": \closevar{current hypothesis},\newline
\hspace*{2em}"predicted\_triggers": \closevar{trigger list},\newline
\hspace*{2em}"predicted\_non\_triggers": \closevar{non-trigger list}\newline
\hspace*{1em}\},\newline
\hspace*{1em}"alternative\_hypotheses":
\closevar{other hypothesis ids, texts, and statuses},\newline
\hspace*{1em}"prior\_tests": \closevar{tests for h},\newline
\hspace*{1em}"used\_test\_prompts":
\closevar{all prior test strings},\newline
\hspace*{1em}"top\_exemplars": \closevar{top three exemplars}\newline
\}
\end{closeprompt}

\appsubsection{Analyzer Agent for Hypothesis Analysis}

\paragraph{System Prompt.}
\begin{closeprompt}
You are the Analyzer module in CAFE. Interpret one real activation observation
in the context of the current hypothesis and its prior tests. In one step,
decide whether to accept, reject, or continue refining the hypothesis. Accept
or reject only when the accumulated evidence is coherent; otherwise choose
continue and sharpen the hypothesis boundary. Cite measured values from the
supplied data and never invent tests or activations.

Return one JSON object only:

\{"action": "accept|reject|continue", "rationale": "...",
"revised\_hypothesis": "...", "confidence": 0.0,
"evidence\_for": ["..."], "evidence\_against": ["..."]\}
\end{closeprompt}

\paragraph{User Prompt.}
\begin{closeprompt}
\{\newline
\hspace*{1em}"current\_hypothesis":
\closevar{current hypothesis},\newline
\hspace*{1em}"latest\_observation":
\closevar{latest activation test},\newline
\hspace*{1em}"test\_history": \closevar{tests for h}\newline
\}
\end{closeprompt}

\appsubsection{Verifier Agent}
\label{app:tokenchangeprompt}
\paragraph{System Prompt.}
\begin{closeprompt}
You are the Verifier module in CAFE, currently making a terminal hypothesis
decision. The primary output-side evidence is TokenChange: tokens with the
largest full-vocabulary mean logit differences on 32 fixed Pile contexts under
+10 and -10 SAE-feature clamps. Treat this as noisy feature-level causal
evidence, not as a generated continuation and not as proof that every listed
token will appear. Compare the semantic pattern in the unique token set with
the current hypothesis and measured activation tests. Semantic alignment
supports accepting the hypothesis; a coherent, different effect supports
rejecting it. The evidence acquisition is feature-level and
hypothesis-independent, while this verification decision is conditioned on the
current hypothesis.

Return one JSON object only:

\{"verdict": "accept|reject", "rationale": "...", "confidence": 0.0,
"aligned\_effects": ["..."], "contradictory\_effects": ["..."]\}
\end{closeprompt}

\paragraph{User Prompt.}
\begin{closeprompt}
\{\newline
\hspace*{1em}"hypothesis": \closevar{current hypothesis},\newline
\hspace*{1em}"activation\_tests": \closevar{tests for h},\newline
\hspace*{1em}"token\_change\_evidence":
\{"tokens": \closevar{stable-deduplicated TokenChange tokens}\},\newline
\hspace*{1em}"allowed\_verdicts": ["accept", "reject"]\newline
\}
\end{closeprompt}

\appsubsection{Final Explanation Synthesis}

\paragraph{System Prompt.}
\begin{closeprompt}
You are the Reviewer module in CAFE. Perform one final cross-hypothesis
consistency review and synthesize the SAE feature explanation. You may not
request, propose, or execute more tests. Use accepted hypotheses as positive
claims, rejected hypotheses as boundaries, and inconclusive hypotheses only as
stated limitations. Preserve distinct facets when evidence supports
polysemanticity. Do not invent activation values or causal effects.

Return one JSON object only:

\{"description": "2-3 precise sentences", "evidence": ["..."],
"labels": ["standalone label"], "limitations": ["..."]\}
\end{closeprompt}

\paragraph{User Prompt.}
\begin{closeprompt}
\{\newline
\hspace*{1em}"feature": \closevar{feature},\newline
\hspace*{1em}"exemplars": \closevar{top five exemplars},\newline
\hspace*{1em}"hypotheses":
\closevar{hypothesis trajectories},\newline
\hspace*{1em}"review\_tests\_allowed": false\newline
\}
\end{closeprompt}

\appsection{Experimental Details}
\appsubsection{Evaluation Metrics}
\label{app:evaluationmetric}

\paragraph{Generative Accuracy.}
Generative Accuracy measures whether an explanation describes inputs that activate the feature \citep{han2026sage}. For each feature, we prompt Claude Sonnet 5 with the final explanation and ask it to generate ten texts that should activate the feature. Each text is passed through the target model to obtain the maximum feature activation across its token positions. The activation threshold is half the mean of the maximum activations of the ten examples retrieved from Neuronpedia. A text counts as successful if its maximum activation reaches or exceeds this threshold. Generative Accuracy is the fraction of successful texts.

\paragraph{Input Score.}
Input Score measures whether an explanation distinguishes inputs that activate a feature from those that do not \citep{gurarieh2025enhancing}. To evaluate an explanation, we prompt Claude Sonnet 5 to generate five texts that should activate the feature and five neutral texts. For each text, we record the maximum feature activation across token positions. An explanation passes this evaluation if the mean activation of the five predicted activating texts exceeds that of the five neutral texts. Input Score is the proportion of evaluated features that pass this test.

\paragraph{Output Score.}
Output Score measures whether an explanation describes how a feature affects the target model's outputs \citep{gurarieh2025enhancing}. For each feature, we generate continuations from three prompts while steering the feature in both positive and negative directions. Each continuation contains up to 25 new tokens, and we use two target KL divergence values of 0.25 and 0.50. The same procedure is repeated for two randomly selected distractor features from the same SAE. Given the three sets of continuations in random order and the final explanation of the target feature, Claude Sonnet 5 selects the set that best matches the explanation. We repeat the judgment three times with different distractors. The score for each feature is the fraction of correct choices, and Output Score is the mean across evaluated features.

\paragraph{Token Consumption.}
To measure the cost of generating each explanation, we count non-cached input tokens and output tokens, including internal retries. This count excludes evaluation calls, abandoned explanation attempts, and the shared computation of TokenChange evidence. Tok is the mean token consumption per feature in thousands.

\appsubsection{Selection of Stagnation Tolerance}
\label{app:hparam-sensitivity}

\begin{figure}[ht]
  \centering
  \includegraphics[width=0.95\columnwidth]{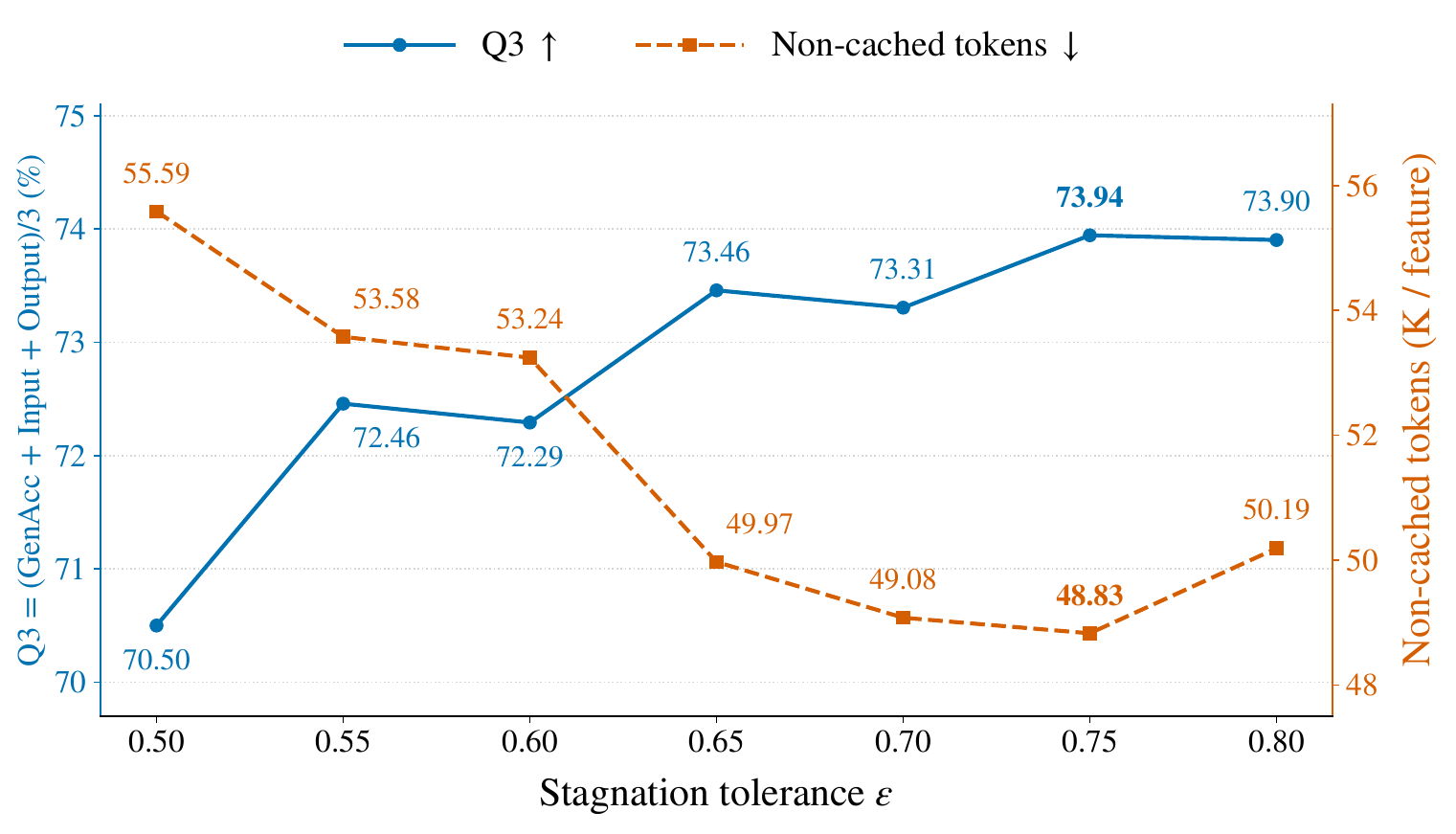}
  \caption{Grid search for stagnation tolerance
  $\varepsilon$.}
  \label{fig:hparam}
\end{figure}

To select the stagnation tolerance $\varepsilon$, we conduct a grid search with GPT-5.4 mini on 80 held-out SAE features, with 40 from Gemma-2-2B and 40 from Llama-3.1-8B-Instruct. The grid search tests seven values of $\varepsilon$ from 0.50 to 0.80 in increments of 0.05, with all other settings fixed. For each value, we run the explanation process once on the development set and evaluate the explanations with Claude Sonnet 5. The composite score, denoted by $Q_3$ in Figure~\ref{fig:hparam}, is the average of the three quality metrics with equal weight. We report this score and mean non-cached token consumption, giving equal weight to the two target models.
As shown in Figure~\ref{fig:hparam}, setting $\varepsilon$ to 0.75 gives the highest composite score of 73.94\% and the lowest token consumption of 48.83k per feature on the development set. We therefore use this value in all subsequent experiments.

\appsubsection{Experimental Settings for Repeated Runs}
\label{app:repeatedruns}
The results of an explanation method can vary because both explanation generation and automatic evaluation rely on LLM agents. 
To measure this variation, we run each method eight times independently on both target models using GPT-5.4 and GPT-5.4 mini. 
All methods start from the same 100 SAE features per target model, with 20 features from each of the five layers described in Section~\ref{sec:exp:settings}. 
The examples from Neuronpedia and the precomputed TokenChange evidence remain fixed. 
In each run, we generate new explanations and evaluate them with newly generated test texts.

To compare methods on the same features, we calculate each metric using only features with valid results, where Claude can give 10 required evaluation texts, for all five methods in all eight runs for each combination of target model and agent. 
A feature is excluded from a metric if any method lacks a valid result in any run. Valid zero scores are retained, and no results are filtered based on their values. 
For each method, we first average the scores across the selected features in each run. Table~\ref{tab:main-results} reports the mean and sample standard deviation of the eight run averages. 
This allows us to compare the methods on the same features and measure how much their results vary across runs.

\begin{table*}[htbp]
\centering
\fontsize{7.5}{9.5}\selectfont
\setlength{\tabcolsep}{0.8pt}
\renewcommand{\arraystretch}{1.12}
\begin{tabular*}{\textwidth}{@{\extracolsep{\fill}}llcccccccc@{}}
\toprule
\textbf{Type} & \textbf{Method}
& \multicolumn{4}{c}{\textbf{Gemma-2 2B}}
& \multicolumn{4}{c}{\textbf{Llama-3.1-8B-Instruct}} \\
\cmidrule(lr){3-6}
\cmidrule(lr){7-10}
& &
\makecell{\textcolor{textblue}{Tok (k)}\,$\downarrow$} &
\makecell{\textcolor{textblue}{Output}\\\textcolor{textblue}{(\%)}$\uparrow$} &
\makecell{GenAcc\\(\%)$\uparrow$} &
\makecell{Input\\(\%)$\uparrow$} &
\makecell{\textcolor{textblue}{Tok (k)}\,$\downarrow$} &
\makecell{\textcolor{textblue}{Output}\\\textcolor{textblue}{(\%)}$\uparrow$} &
\makecell{GenAcc\\(\%)$\uparrow$} &
\makecell{Input\\(\%)$\uparrow$} \\
\midrule
\rowcolor{modelgray}
\multicolumn{10}{l}{\textit{Agent: GPT-5.4}} \\
 & Neuronpedia
& \mbox{[9.55,\thinspace 11.85]} & \mbox{[72.95,\thinspace 76.28]} & \mbox{[37.73,\thinspace 39.23]} & \mbox{[83.09,\thinspace 86.44]}
& \mbox{[30.36,\thinspace 35.08]} & \mbox{[59.12,\thinspace 64.38]} & \mbox{[27.78,\thinspace 30.14]} & \mbox{[71.73,\thinspace 76.77]} \\
\multirow{-2}{*}{\textbf{Single-pass}} & EnsembleR
& \mbox{[20.48,\thinspace 33.12]} & \mbox{[80.60,\thinspace 84.96]} & \mbox{[55.37,\thinspace 57.51]} & \mbox{[95.24,\thinspace 96.69]}
& \mbox{[24.16,\thinspace 58.93]} & \mbox{[63.09,\thinspace 69.74]} & \mbox{[40.36,\thinspace 42.16]} & \mbox{[81.27,\thinspace 84.73]} \\
\midrule
 & SAGE
& \mbox{[287.37,\thinspace 411.24]} & \mbox{[73.25,\thinspace 77.43]} & \mbox{[66.60,\thinspace 68.69]} & \mbox{[95.55,\thinspace 97.16]}
& \mbox{[247.65,\thinspace 391.83]} & \mbox{[58.70,\thinspace 62.55]} & \mbox{[61.34,\thinspace 63.81]} & \mbox{[85.29,\thinspace 87.96]} \\
 & SAGE w/ \ours
& \mbox{[239.32,\thinspace 382.11]} & \mbox{[71.93,\thinspace 77.30]} & \mbox{[65.26,\thinspace 67.42]} & \mbox{[93.94,\thinspace 95.90]}
& \mbox{[227.50,\thinspace 344.49]} & \mbox{[58.67,\thinspace 63.92]} & \mbox{[62.67,\thinspace 66.28]} & \mbox{[85.91,\thinspace 88.34]} \\
\multirow{-3}{*}{\makecell{\textbf{Iterative}\\\textbf{Agentic}}} & \textbf{\ours\ (Ours)}
& \mbox{[62.29,\thinspace 63.57]} & \mbox{[75.08,\thinspace 79.09]} & \mbox{[65.92,\thinspace 69.29]} & \mbox{[94.38,\thinspace 95.98]}
& \mbox{[71.77,\thinspace 72.73]} & \mbox{[60.76,\thinspace 62.82]} & \mbox{[56.49,\thinspace 60.99]} & \mbox{[86.53,\thinspace 89.97]} \\
\midrule
\rowcolor{modelgray}
\multicolumn{10}{l}{\textit{Agent: GPT-5.4 mini}} \\
 & Neuronpedia
& \mbox{[2.91,\thinspace 7.67]} & \mbox{[72.39,\thinspace 76.66]} & \mbox{[29.81,\thinspace 33.71]} & \mbox{[81.11,\thinspace 86.97]}
& \mbox{[5.27,\thinspace 23.24]} & \mbox{[58.14,\thinspace 63.52]} & \mbox{[22.81,\thinspace 25.45]} & \mbox{[65.55,\thinspace 69.45]} \\
\multirow{-2}{*}{\textbf{Single-pass}} & EnsembleR
& \mbox{[9.22,\thinspace 23.73]} & \mbox{[81.07,\thinspace 83.79]} & \mbox{[46.36,\thinspace 49.56]} & \mbox{[89.09,\thinspace 91.50]}
& \mbox{[36.96,\thinspace 60.91]} & \mbox{[59.60,\thinspace 64.82]} & \mbox{[29.96,\thinspace 32.26]} & \mbox{[76.59,\thinspace 79.41]} \\
\midrule
 & SAGE
& \mbox{[141.88,\thinspace 262.91]} & \mbox{[72.06,\thinspace 75.62]} & \mbox{[57.27,\thinspace 60.78]} & \mbox{[90.94,\thinspace 95.49]}
& \mbox{[416.10,\thinspace 641.88]} & \mbox{[57.93,\thinspace 61.74]} & \mbox{[53.04,\thinspace 57.21]} & \mbox{[83.43,\thinspace 86.07]} \\
 & SAGE w/ \ours
& \mbox{[122.14,\thinspace 172.70]} & \mbox{[71.78,\thinspace 76.50]} & \mbox{[57.49,\thinspace 60.69]} & \mbox{[91.23,\thinspace 94.15]}
& \mbox{[152.13,\thinspace 239.24]} & \mbox{[57.47,\thinspace 61.53]} & \mbox{[54.62,\thinspace 57.16]} & \mbox{[84.74,\thinspace 87.26]} \\
\multirow{-3}{*}{\makecell{\textbf{Iterative}\\\textbf{Agentic}}} & \textbf{\ours\ (Ours)}
& \mbox{[49.95,\thinspace 51.78]} & \mbox{[74.81,\thinspace 78.19]} & \mbox{[60.12,\thinspace 63.33]} & \mbox{[92.16,\thinspace 94.27]}
& \mbox{[58.81,\thinspace 61.03]} & \mbox{[57.00,\thinspace 63.25]} & \mbox{[43.84,\thinspace 49.53]} & \mbox{[79.83,\thinspace 83.17]} \\
\bottomrule
\end{tabular*}
\caption{95\% confidence intervals for the mean results over eight runs in Table~\ref{tab:main-results}. We report the quality metrics as percentages and token consumption in thousands of non-cached explanation tokens per feature.}
\label{tab:main-result-repeat8-mean-ci}
\end{table*}

\appsubsection{Analysis of Main Results}
\label{app:main-result-repeat8}

\paragraph{Confidence Intervals for Main Results.}

To estimate uncertainty in the mean results of each method, we compute 95\% confidence intervals using Student's $t$-distribution with seven degrees of freedom. The intervals use the eight unrounded run averages and assume approximately independent runs and normally distributed run means. We compute each interval separately without adjusting for multiple comparisons. As shown in Table~\ref{tab:main-result-repeat8-mean-ci}, the intervals for the token consumption of \ours\ lie entirely below those of SAGE and SAGE w/ \ours\ for both target models and both agents.

\paragraph{Token savings persist across features and runs.}
To examine whether token savings persist across features, we compute 95\% bootstrap confidence intervals for the differences between \ours\ and SAGE on the same features. For each feature, we subtract the mean result of SAGE over eight runs from that of \ours. We draw 10,000 bootstrap samples by resampling features with replacement within each SAE layer. Each sample uses the same features for both methods and keeps the eight observed runs fixed. The intervals are given by the 2.5th and 97.5th percentiles of the sampled mean differences, without adjustment for multiple comparisons. Across all four settings, each with 97 to 100 valid features for token consumption, the intervals for the differences in token consumption lie entirely below zero. The same result holds when we also resample the runs independently for each method. These results show that the token savings persist when we account for variation across features and runs.

\paragraph{\ours\ uses fewer tokens on nearly all features.}
Table~\ref{tab:main-results} reports average results across features. These averages do not tell us how often \ours\ uses fewer tokens or gives better explanations. We therefore compare \ours\ with SAGE on individual features across all four combinations of target models and agents, as shown in Table~\ref{tab:main-repeat8-paired-feature-differences-all-configs}. For each metric, we use the same common set of features as in Table~\ref{tab:main-results}. For each feature, we average the results of each method over eight runs and subtract the average of SAGE from that of \ours. All differences are computed before rounding. A feature is counted as unchanged if the absolute difference is no greater than $10^{-4}$ in the reported units. Otherwise, we count it as an increase or a decrease according to the sign of the difference. 
In each of the four settings, \ours\ used fewer tokens than SAGE on at least 97.96\% of the features evaluated by both methods.
Both Input Score and Output Score also improve or remain unchanged on most features in each setting. For example, with GPT-5.4 mini on Gemma-2-2B, Generative Accuracy improves or remains unchanged on 68.42\% of 95 features, with a mean increase of 2.70 percentage points. These results show that the token savings of \ours\ extend to nearly all features, while many features retain their explanation quality.

The drop in GenAcc occurs on Llama-3.1-8B-Instruct with GPT-5.4 mini. In this setting, CAFE uses fewer tokens on 99 of 100 features and matches or exceeds SAGE on 75 of 100 features in Input Score and 64 of 100 in Output Score. 
GenAcc declines on 53 of 98 features, with a mean decrease of 8.44 percentage points across all 98 features.
To investigate this drop, we examine prompts designed to activate the target feature during refinement. 
44.7\% of these prompts succeed on Llama, compared with 55.0\% on Gemma. 
The lower hit rate may suggest that the agent obtains fewer confirmed positive examples per test to guide refinement on Llama.

\begin{table*}[t]
\centering
\footnotesize
\setlength{\tabcolsep}{3pt}
\renewcommand{\arraystretch}{1.04}
\begin{tabular*}{\textwidth}{@{\extracolsep{\fill}}lrrrrrrrrr@{}}
\toprule
\textbf{Metric} & \textbf{N} & \textbf{Mean $\Delta$} & \textbf{SD} & \textbf{Median $\Delta$} & \textbf{Min $\Delta$} & \textbf{Max $\Delta$} & \textbf{Inc.\ (\%)} & \textbf{Unch.\ (\%)} & \textbf{Dec.\ (\%)} \\
\midrule
\rowcolor{modelgray}
\multicolumn{10}{l}{\textbf{Gemma-2-2B} \quad {\small\textit{Agent: GPT-5.4}}} \\
GenAcc & 97 & -0.04 & 21.22 & 0.00 & -77.50 & +71.25 & 43.30 & 15.46 & 41.24 \\
Input & 96 & -1.17 & 12.96 & 0.00 & -37.50 & +62.50 & 7.29 & 76.04 & 16.67 \\
Output & 98 & +1.74 & 9.94 & 0.00 & -37.50 & +25.00 & 36.73 & 43.88 & 19.39 \\
Tok & 98 & -286.37 & 170.10 & -225.73 & -1123.64 & +29.35 & 2.04 & 0.00 & 97.96 \\
\midrule
\rowcolor{modelgray}
\multicolumn{10}{l}{\textbf{Llama-3.1-8B-Instruct} \quad {\small\textit{Agent: GPT-5.4}}} \\
GenAcc & 100 & -3.84 & 18.68 & -1.88 & -73.75 & +51.25 & 33.00 & 16.00 & 51.00 \\
Input & 100 & +1.62 & 12.52 & 0.00 & -25.00 & +75.00 & 14.00 & 76.00 & 10.00 \\
Output & 100 & +1.17 & 13.24 & 0.00 & -37.50 & +45.83 & 35.00 & 34.00 & 31.00 \\
Tok & 100 & -247.49 & 172.06 & -174.74 & -1097.78 & -67.59 & 0.00 & 0.00 & 100.00 \\
\midrule
\rowcolor{modelgray}
\multicolumn{10}{l}{\textbf{Gemma-2-2B} \quad {\small\textit{Agent: GPT-5.4 mini}}} \\
GenAcc & 95 & +2.70 & 14.97 & +2.50 & -35.00 & +38.75 & 58.95 & 9.47 & 31.58 \\
Input & 94 & 0.00 & 16.50 & 0.00 & -75.00 & +50.00 & 12.77 & 72.34 & 14.89 \\
Output & 97 & +2.66 & 13.87 & 0.00 & -33.33 & +54.17 & 35.05 & 44.33 & 20.62 \\
Tok & 97 & -151.53 & 115.22 & -111.67 & -655.62 & -6.57 & 0.00 & 0.00 & 100.00 \\
\midrule
\rowcolor{modelgray}
\multicolumn{10}{l}{\textbf{Llama-3.1-8B-Instruct} \quad {\small\textit{Agent: GPT-5.4 mini}}} \\
GenAcc & 98 & -8.44 & 22.85 & -5.00 & -60.00 & +47.50 & 26.53 & 19.39 & 54.08 \\
Input & 100 & -3.25 & 16.73 & 0.00 & -75.00 & +62.50 & 14.00 & 61.00 & 25.00 \\
Output & 100 & +0.29 & 14.11 & 0.00 & -54.17 & +54.17 & 37.00 & 27.00 & 36.00 \\
Tok & 100 & -469.07 & 377.84 & -358.70 & -1624.93 & +33.38 & 1.00 & 0.00 & 99.00 \\
\bottomrule
\end{tabular*}
\caption{Differences between \ours\ and SAGE on individual features. We subtract the results of SAGE from those of \ours\ and denote the difference by $\Delta$. For each metric, $N$ is the number of features, and SD is the sample standard deviation of the differences. Inc., Unch., and Dec. denote the percentages of features with increased, unchanged, and decreased values, respectively. Differences in explanation quality are measured in percentage points, and differences in token consumption are measured in thousands of non-cached tokens per feature. We set $W$ to 3 and $\varepsilon$ to 0.75.}
\label{tab:main-repeat8-paired-feature-differences-all-configs}
\end{table*}

\begin{table*}[htbp]
\centering
\small
\begin{tabular}{lccccc}
\toprule
\textbf{Agent (Function)} & \textbf{Calls} & \textbf{Uncached In (k)} & \textbf{Cached In (k)} & \textbf{Output (k)} & \textbf{Cost (\$)} \\
\midrule
Explainer (Initial Proposal) & 1.01 & 4.92 & 0.57 & 0.71 & 0.0069 \\
Designer (Test Generation) & 10.53 & 23.05 & 0.41 & 1.19 & 0.0227 \\
Analyzer (Iterative Refinement) & 10.13 & 6.42 & 0.00 & 3.82 & 0.0220 \\
Verifier (Terminal Verification) & 2.25 & 1.72 & 0.00 & 0.53 & 0.0037 \\
Reviewer (Final Synthesis) & 1.00 & 8.16 & 0.08 & 0.34 & 0.0077 \\
\midrule
\textbf{Total} & \textbf{24.92} & \textbf{44.27} & \textbf{1.06} & \textbf{6.59} & \textbf{0.0630} \\
\bottomrule
\end{tabular}
\caption{Average number of API calls, token consumption in thousands, and estimated API cost per feature for each agent in \ours\ on Gemma-2-2B with GPT-5.4 mini.}
\label{tab:stage-cost}
\end{table*}

\appsubsection{Cost Analysis}
\label{app:cost-analysis}

\paragraph{\ours\ reduces total token consumption.}
Table~\ref{tab:main-results} reports non-cached explanation tokens. We also report total token consumption in Table~\ref{tab:total-tokens}, including cached input tokens, non-cached input tokens, and output tokens. Across the four combinations of target models and agents, \ours\ uses 51.9k to 72.5k total tokens per feature, compared with 663.2k to 3,338.0k for SAGE, corresponding to a reduction of 91.5\% to 98.2\%. SAGE w/ \ours\ also uses fewer total tokens than SAGE in all four settings. The token savings thus extend to the full explanation process, including cached inputs.

\begin{table}[!ht]
\centering
\footnotesize
\setlength{\tabcolsep}{3pt}
\begin{tabular*}{\columnwidth}{@{\extracolsep{\fill}}llrr@{}}
\toprule
\textbf{Agent} & \textbf{Method} & \makecell{\textbf{Gemma-2-2B}\\\textbf{(k)}} & \makecell{\textbf{Llama-3.1-8B}\\\textbf{(k)}} \\
\midrule
\multirow{5}{*}{GPT-5.4}
 & Neuronpedia & 11.8 & 37.0 \\
 & EnsembleR & 33.9 & 75.8 \\
 & SAGE & 844.3 & 857.8 \\
 & SAGE w/ \ours & 751.4 & 789.4 \\
 & \textbf{\ours} & \textbf{63.1} & \textbf{72.5} \\
\midrule
\multirow{5}{*}{\makecell[l]{GPT-5.4\\mini}}
 & Neuronpedia & 11.8 & 37.0 \\
 & EnsembleR & 34.2 & 75.8 \\
 & SAGE & 663.2 & 3338.0 \\
 & SAGE w/ \ours & 328.8 & 638.6 \\
 & \textbf{\ours} & \textbf{51.9} & \textbf{60.8} \\
\bottomrule
\end{tabular*}
\caption{Average total token consumption per feature over eight independent runs for each target model and agent. We count cached input tokens, non-cached input tokens, and output tokens, reported in thousands.}
\label{tab:total-tokens}
\end{table}

\begin{table*}[htbp]
\centering
\footnotesize
\setlength{\tabcolsep}{1.2pt}
\renewcommand{\arraystretch}{1.12}
\begin{tabular*}{\textwidth}{@{\extracolsep{\fill}}>{\raggedright\arraybackslash}m{4.8cm}*{8}{>{\centering\arraybackslash}m{1.3cm}}@{}}
\toprule
& \multicolumn{4}{c}{\textbf{Llama-3.1-8B-Instruct}} & \multicolumn{4}{c}{\textbf{Gemma-2-2B}} \\
\cmidrule(lr){2-5}\cmidrule(lr){6-9}
\textbf{Setup} & \mbox{\textbf{\textcolor{textblue}{Tok (k)}$\downarrow$}} & \makecell{\textbf{\textcolor{textblue}{Output}}\\\textbf{\textcolor{textblue}{(\%)}$\uparrow$}} & \makecell{\textbf{GenAcc}\\\textbf{(\%)$\uparrow$}} & \makecell{\textbf{Input}\\\textbf{(\%)$\uparrow$}} & \mbox{\textbf{\textcolor{textblue}{Tok (k)}$\downarrow$}} & \makecell{\textbf{\textcolor{textblue}{Output}}\\\textbf{\textcolor{textblue}{(\%)}$\uparrow$}} & \makecell{\textbf{GenAcc}\\\textbf{(\%)$\uparrow$}} & \makecell{\textbf{Input}\\\textbf{(\%)$\uparrow$}} \\
\midrule
\textbf{\ours} & 72.3{\scriptsize\color{black!50}$\pm$0.9} & 64.9{\scriptsize\color{black!50}$\pm$3.1} & 56.6{\scriptsize\color{black!50}$\pm$3.5} & 90.6{\scriptsize\color{black!50}$\pm$3.4} & 58.8{\scriptsize\color{black!50}$\pm$2.4} & 79.9{\scriptsize\color{black!50}$\pm$3.7} & 71.4{\scriptsize\color{black!50}$\pm$3.0} & 96.2{\scriptsize\color{black!50}$\pm$2.3} \\
\ours\ w/o TC & 66.0{\scriptsize\color{black!50}$\pm$2.7} & 62.4{\scriptsize\color{black!50}$\pm$4.7} & 60.0{\scriptsize\color{black!50}$\pm$3.3} & 93.4{\scriptsize\color{black!50}$\pm$1.8} & 57.1{\scriptsize\color{black!50}$\pm$1.9} & 74.5{\scriptsize\color{black!50}$\pm$4.1} & 72.8{\scriptsize\color{black!50}$\pm$2.7} & 98.1{\scriptsize\color{black!50}$\pm$2.2} \\
3-iteration \ours\ w/o SH & 65.0{\scriptsize\color{black!50}$\pm$2.0} & 63.7{\scriptsize\color{black!50}$\pm$4.2} & 56.0{\scriptsize\color{black!50}$\pm$3.7} & 91.6{\scriptsize\color{black!50}$\pm$3.2} & 55.6{\scriptsize\color{black!50}$\pm$1.7} & 79.0{\scriptsize\color{black!50}$\pm$2.3} & 70.2{\scriptsize\color{black!50}$\pm$2.7} & 97.0{\scriptsize\color{black!50}$\pm$1.1} \\
3-iteration \ours\ w/o (SH and TC) & 63.5{\scriptsize\color{black!50}$\pm$1.4} & 65.1{\scriptsize\color{black!50}$\pm$3.2} & 58.4{\scriptsize\color{black!50}$\pm$2.1} & 90.6{\scriptsize\color{black!50}$\pm$2.4} & 55.3{\scriptsize\color{black!50}$\pm$1.1} & 74.2{\scriptsize\color{black!50}$\pm$2.3} & 73.0{\scriptsize\color{black!50}$\pm$3.2} & 97.6{\scriptsize\color{black!50}$\pm$2.4} \\
4-iteration \ours\ w/o SH & 80.2{\scriptsize\color{black!50}$\pm$3.1} & 65.9{\scriptsize\color{black!50}$\pm$3.3} & 59.0{\scriptsize\color{black!50}$\pm$2.2} & 90.3{\scriptsize\color{black!50}$\pm$2.6} & 69.3{\scriptsize\color{black!50}$\pm$1.9} & 78.7{\scriptsize\color{black!50}$\pm$3.7} & 72.7{\scriptsize\color{black!50}$\pm$3.0} & 95.9{\scriptsize\color{black!50}$\pm$1.8} \\
4-iteration \ours\ w/o (SH and TC) & 76.2{\scriptsize\color{black!50}$\pm$1.9} & 63.4{\scriptsize\color{black!50}$\pm$3.2} & 61.1{\scriptsize\color{black!50}$\pm$4.3} & 94.1{\scriptsize\color{black!50}$\pm$2.3} & 67.9{\scriptsize\color{black!50}$\pm$2.8} & 77.6{\scriptsize\color{black!50}$\pm$3.4} & 76.0{\scriptsize\color{black!50}$\pm$3.3} & 98.4{\scriptsize\color{black!50}$\pm$1.0} \\
5-iteration \ours\ w/o SH & 93.9{\scriptsize\color{black!50}$\pm$3.0} & 64.6{\scriptsize\color{black!50}$\pm$3.3} & 58.9{\scriptsize\color{black!50}$\pm$3.1} & 92.9{\scriptsize\color{black!50}$\pm$2.7} & 80.7{\scriptsize\color{black!50}$\pm$1.6} & 77.7{\scriptsize\color{black!50}$\pm$2.1} & 75.0{\scriptsize\color{black!50}$\pm$4.0} & 97.8{\scriptsize\color{black!50}$\pm$2.0} \\
5-iteration \ours\ w/o (SH and TC) & 90.6{\scriptsize\color{black!50}$\pm$2.4} & 64.6{\scriptsize\color{black!50}$\pm$5.7} & 63.5{\scriptsize\color{black!50}$\pm$3.0} & 94.4{\scriptsize\color{black!50}$\pm$1.8} & 80.3{\scriptsize\color{black!50}$\pm$1.9} & 75.7{\scriptsize\color{black!50}$\pm$3.8} & 74.9{\scriptsize\color{black!50}$\pm$1.9} & 97.8{\scriptsize\color{black!50}$\pm$1.6} \\
6-iteration \ours\ w/o SH & 107.2{\scriptsize\color{black!50}$\pm$3.4} & 64.7{\scriptsize\color{black!50}$\pm$2.6} & 60.3{\scriptsize\color{black!50}$\pm$3.1} & 94.6{\scriptsize\color{black!50}$\pm$1.5} & 92.7{\scriptsize\color{black!50}$\pm$2.1} & 78.2{\scriptsize\color{black!50}$\pm$3.8} & 74.8{\scriptsize\color{black!50}$\pm$1.9} & 97.0{\scriptsize\color{black!50}$\pm$2.3} \\
6-iteration \ours\ w/o (SH and TC) & 104.6{\scriptsize\color{black!50}$\pm$3.0} & 65.6{\scriptsize\color{black!50}$\pm$5.8} & 62.0{\scriptsize\color{black!50}$\pm$3.4} & 96.2{\scriptsize\color{black!50}$\pm$2.5} & 90.6{\scriptsize\color{black!50}$\pm$1.8} & 75.2{\scriptsize\color{black!50}$\pm$4.5} & 75.0{\scriptsize\color{black!50}$\pm$1.3} & 98.4{\scriptsize\color{black!50}$\pm$1.5} \\
Early TC Evidence & 71.7{\scriptsize\color{black!50}$\pm$1.4} & 65.7{\scriptsize\color{black!50}$\pm$2.9} & 52.1{\scriptsize\color{black!50}$\pm$3.5} & 87.2{\scriptsize\color{black!50}$\pm$5.0} & 61.8{\scriptsize\color{black!50}$\pm$0.9} & 79.9{\scriptsize\color{black!50}$\pm$4.5} & 69.6{\scriptsize\color{black!50}$\pm$3.2} & 92.7{\scriptsize\color{black!50}$\pm$2.8} \\
\bottomrule
\end{tabular*}
\caption{Ablation results with GPT-5.4 on two target models. TC: TokenChange. SH: stagnation-aware handoff rule. We report the mean and sample standard deviation over eight runs. 
Token consumption is measured in thousands of non-cached explanation tokens per feature. 
For configurations using stagnation-aware handoff, we set $W$ to 3 and $\varepsilon$ to 0.75. 
}
\label{tab:ablation-gpt54}
\end{table*}

\paragraph{Test generation and hypothesis refinement account for most of the API cost.}
Table~\ref{tab:stage-cost} reports the average number of API calls, token consumption, and estimated API cost per feature for each agent in \ours\ on Gemma-2-2B with GPT-5.4 mini. 
The Designer and Analyzer, which generate tests and refine hypotheses, together account for approximately 71\% of the total API cost. 
The Verifier, which performs terminal verification, accounts for approximately 6\%.
We also measure runtime with Gemma-2-2B deployed locally and GPT-5.4 mini accessed via API. 
Activation testing takes an average of 0.26 seconds per feature, including tokenization and SAE processing. 
Computing TokenChange evidence takes approximately 3.51 seconds per feature. 
The evidence is computed once and cached for reuse across hypotheses and runs. 
With TokenChange evidence already cached, \ours\ takes an average of 77.1 seconds per feature end to end. 
Because wall-clock time depends on local hardware, network conditions, and API server load, we use token consumption and estimated API cost as our primary metrics for comparing efficiency across methods.

\appsubsection{Details of the Ablation Study}
\label{app:ablation-repeat8}

\paragraph{Experimental Setups.}
To examine the contributions of stagnation-aware handoff and TokenChange evidence, we evaluate the eleven configurations in Table~\ref{tab:ablation} on the same set of 50 planned SAE features per target model. Each configuration uses GPT-5.4 mini as the agent model and is evaluated over eight runs. 
The other settings follow Section~\ref{sec:exp:settings}.
For configurations without stagnation-aware handoff, we use fixed iteration budgets of three, four, five, or six activation tests per hypothesis. 
For configurations without TokenChange, the Verifier Agent makes its decision using only activation evidence. 
Early TC Evidence retains stagnation-aware handoff and removes TokenChange evidence from terminal verification into the Analyzer Agent during refinement.

\paragraph{Stagnation-aware handoff reduces token consumption compared with longer fixed budgets.}

To examine how the ablation results vary across runs, we compute 95\% confidence intervals for the mean results in Table~\ref{tab:ablation}. 
The intervals are computed from the eight unrounded run means using Student's $t$-distribution with seven degrees of freedom. This assumes approximately independent runs and normally distributed run means given the fixed feature sets and shared experimental materials. We restrict the intervals for the quality metrics to the range from 0 to 100 and do not adjust them for multiple comparisons.
The confidence intervals for mean token consumption show consistent savings over the longer fixed budgets. With TokenChange evidence, the interval for \ours\ lies entirely below those of the variants with five or six iterations on Llama and four to six iterations on Gemma. Without TokenChange evidence, the interval for the configuration with stagnation-aware handoff also lies below those of the variants with four to six iterations on both models. The intervals for the three quality metrics overlap those of \ours\ in most comparisons, with a few exceptions on Gemma. 
With TokenChange, \ours’s mean Output Score, Generative Accuracy, and Input Score on Llama are higher by 1.6, 0.7, and 0.5 percentage points, respectively, than those of the four-iteration variant, and by 0.3, 1.0, and 0.8 points than those of the five-iteration variant, as shown in Table~\ref{tab:ablation}.

\paragraph{Ablation Results with GPT-5.4.}
To examine whether the ablation results also hold with a stronger agent model, we repeat the study with GPT-5.4 and include SAGE as a reference. 
As shown in Table~\ref{tab:ablation-gpt54}, \ours\ uses fewer tokens than the variant with six iterations and TokenChange evidence on both target models. However, its mean Generative Accuracy is lower on both models. 
With stagnation-aware handoff, adding TokenChange evidence increases the mean Output Score by 2.5 percentage points on Llama and 5.4 percentage points on Gemma, while the mean Generative Accuracy and Input Score decrease on both models. 
These results indicate that TokenChange evidence mainly benefits the output-side quality of expalantions in this setting.

\begin{table}[H]
\centering
\scriptsize
\setlength{\tabcolsep}{1.5pt}
\renewcommand{\arraystretch}{1.12}
\begin{tabular*}{\columnwidth}{@{\extracolsep{\fill}}lrrrr@{}}
\toprule
\textbf{Method} & \textbf{Tok (k)}$\downarrow$ & \makecell{\textbf{Output}\\\textbf{(\%)}$\uparrow$} & \makecell{\textbf{GenAcc}\\\textbf{(\%)}$\uparrow$} & \makecell{\textbf{Input}\\\textbf{(\%)}$\uparrow$} \\
\midrule
SAGE & 204.9{\scriptsize\color{black!55}$\pm$72.6} & 73.17{\scriptsize\color{black!55}$\pm$2.18} & 60.23{\scriptsize\color{black!55}$\pm$2.19} & 94.11{\scriptsize\color{black!55}$\pm$2.91} \\
\makecell[l]{SAGE w/ \ours\\unsigned} & 147.6{\scriptsize\color{black!55}$\pm$28.5} & 73.58{\scriptsize\color{black!55}$\pm$2.85} & 60.41{\scriptsize\color{black!55}$\pm$1.82} & 94.25{\scriptsize\color{black!55}$\pm$1.74} \\
\makecell[l]{SAGE w/ \ours\\signed} & 176.9{\scriptsize\color{black!55}$\pm$19.8} & 72.66{\scriptsize\color{black!55}$\pm$3.26} & 60.64{\scriptsize\color{black!55}$\pm$1.98} & 94.11{\scriptsize\color{black!55}$\pm$3.39} \\
\midrule
\makecell[l]{\ours\\unsigned} & 50.8{\scriptsize\color{black!55}$\pm$1.2} & 75.96{\scriptsize\color{black!55}$\pm$2.01} & 62.77{\scriptsize\color{black!55}$\pm$1.86} & 93.53{\scriptsize\color{black!55}$\pm$1.37} \\
\makecell[l]{\ours\\signed} & 55.9{\scriptsize\color{black!55}$\pm$2.3} & 78.53{\scriptsize\color{black!55}$\pm$1.65} & 62.93{\scriptsize\color{black!55}$\pm$1.69} & 94.68{\scriptsize\color{black!55}$\pm$1.62} \\
\bottomrule
\end{tabular*}
\caption{Results with unsigned and signed TokenChange evidence on Gemma-2-2B with GPT-5.4 mini. We use the unsigned variant in the main experiments.}
\label{tab:signed-tc}
\end{table}

\appsubsection{Effect of Signed TokenChange Evidence}
\label{app:signed-tc}

We test whether explicitly labeling the direction of logit changes helps the Verifier assess feature explanations. For each SAE feature, we set its activation to \(+10\) or \(-10\) and measure the resulting changes in the target model’s output logits on the same input contexts. For each intervention, we select vocabulary tokens with the largest average logit increases and those with the largest average logit decreases.
Our default unsigned format, following EnsembleR \citep{gurarieh2025enhancing}, merges the four groups, removes duplicates, and gives the Verifier only the selected vocabulary tokens. The signed format presents the same tokens in their original four groups, so the Verifier can tell which intervention produced each change and whether the token’s logit increased or decreased.
We evaluate both formats in \ours\ and SAGE w/ \ours\ on Gemma-2-2B with GPT-5.4 mini across eight runs (Table~\ref{tab:signed-tc}). 
In \ours, signed evidence raises the mean Output Score by 2.57 percentage points and increases token consumption from 50.8k to 55.9k per feature. Mean Input Score and Generative Accuracy rise by 1.15 and 0.16 percentage points, respectively. 
In SAGE w/ \ours, signed evidence lowers the mean Output Score by 0.92 percentage points, but increases token consumption from 147.6k to 176.9k per feature. 
Given these mixed results and the single target–agent model pair tested, we retain the unsigned format in the main experiments.

\end{document}